\PassOptionsToPackage{table}{xcolor}
\documentclass[10pt,twocolumn,letterpaper]{article}

\usepackage{cvpr}              
\usepackage{booktabs,array}
\usepackage{xcolor}
\definecolor{oursbg}{HTML}{FFF4EA}

\usepackage{microtype}

\makeatletter
\renewcommand\paragraph{\@startsection{paragraph}{4}{\z@}%
  {1.2ex \@plus .4ex \@minus .2ex}{-1em}{\normalfont\normalsize\bfseries}}
\makeatother

\providecommand{\method}{DexWavelet}

\usepackage{amsthm}
\usepackage{multirow}
\newtheorem{proposition}{Proposition}[section]
\theoremstyle{remark}
\newtheorem*{remark}{Remark}

\definecolor{cvprblue}{rgb}{0.21,0.49,0.74}
\usepackage[pagebackref,breaklinks,colorlinks,allcolors=cvprblue]{hyperref}

\def\confName{CVPR}
\def\confYear{2027}
\providecommand{\method}{DexWavelet}
\title{\method{}: Wavelet-Domain Action Refinement for Dexterous Embodied Policies}

\author{
Changchuan Yang$^{1,*}$ \quad
Haoxuan Xu$^{2,*}$ \quad
Tianfu Li$^{3}$ \quad
Ziyu Jian$^{4}$ \\[3pt]
Yunfan Lou$^{5}$ \quad
Yutong Shen$^{6}$ \quad
Yaoyu Yang$^{1}$ \quad
Wenbo Chen$^{3}$ \quad
Guanzhong Tian$^{1,\dagger}$ \\[6pt]
$^{1}$Zhejiang University \\
$^{2}$The Hong Kong University of Science and Technology \\
$^{3}$The Hong Kong University of Science and Technology (Guangzhou) \\
$^{4}$Sun Yat-sen University \quad
$^{5}$National University of Singapore \\
$^{6}$Beijing University of Technology \\[3pt]
{\small $^{*}$Equal contribution. \quad
$^{\dagger}$Corresponding author.}
}

\begin{document}
\maketitle
\begin{abstract}
Embodied foundation models with flow-matching action heads achieve high success rates with
parallel-jaw grippers, but their success rates drop markedly on dexterous hands.
Existing methods narrow this gap with more data, hand-specific designs or post-training,
all of which are costly.
We analyze the failures of a strong flow-matching policy and find that most failures occur
when the hand closes before the arm reaches a suitable pose.
These arm errors differ across frequency bands.
The coarse trajectory in the low-frequency band is slightly attenuated, while the fine
motion in the high-frequency band is misaligned with the demonstrations.
Based on this analysis, we propose \method{}, which takes StarVLA-GR00T-Qwen3 and adds a
lightweight wavelet module on its flow head.
A low-band adapter restores the coarse trajectory.
A high-band corrector removes the misaligned fine motion with a learnable undecimated
wavelet and per-band temporal self-attention.
\method{} requires no additional data or pretraining.
On the RoboCasa GR1 tabletop benchmark, it achieves the highest average success rate among
the compared methods, including methods that rely on large-scale pretraining or human
videos.
On six real-world tasks with two 7-DoF arms and two 20-DoF dexterous hands, \method{}
achieves the highest success rate on every task and surpasses GR00T-N1.7, which is
pretrained on about 20K hours of human video, by 6.7 points on average.
\end{abstract}
    
\begin{figure}[t]
  \centering
  \includegraphics[width=\linewidth]{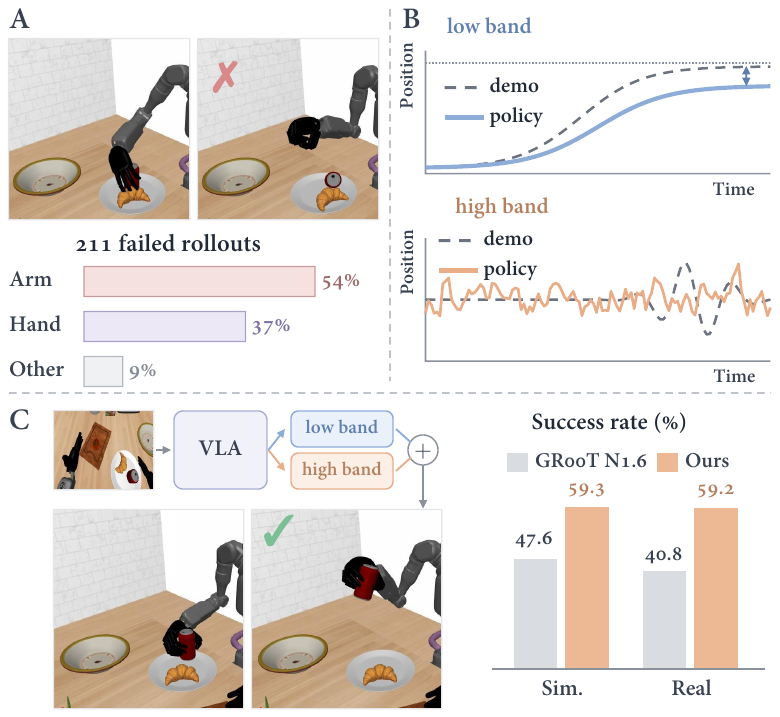}
  \caption{\textbf{Why flow-matching policies fail at dexterous manipulation, and how
  \method{} fixes it.}
  \textbf{(a)}~In most failed episodes, the hand closes before the arm reaches the object.
  \textbf{(b)}~The arm errors differ across frequency bands. The low band is slightly
  attenuated, and the high band contains jitter that is not aligned with the
  demonstrations.
  \textbf{(c)}~\method{} restores the low band and corrects the high band of the predicted
  action. The arm then arrives before the hand closes, and the average success rate
  improves.}
  \label{fig:teaser}
\end{figure}

\section{Introduction}
\label{sec:intro}

Embodied foundation models have made rapid progress in robot
manipulation~\cite{brohan2023rt2,kim2024openvla,black2024pi0,bjorck2025gr00t}.
Existing vision-language-action (VLA) and video-action (VAM) models typically attach an
action head to a pretrained backbone~\cite{black2024pi0,bjorck2025gr00t,ma2026dit4dit},
and flow matching~\cite{lipman2023flow} has become the prevailing choice for this head.
With parallel-jaw grippers, these models already reach high success rates on standard
pick-and-place benchmarks~\cite{kim2025oft,starvla2026}.
However, complex manipulation requires dexterous hands, and the success rates of the same
models drop markedly when they control arms with dexterous
hands~\cite{starvla2026,nasiriany2024robocasa}.
This gap makes dexterous manipulation a promising direction for foundation models.

Existing methods improve dexterous manipulation in three directions.
Pretraining-based methods learn from cross-embodiment robot data and, in some cases,
large collections of human videos~\cite{bjorck2025gr00t,luo2025beingh0,wen2025dexvla,lyu2026lda,liu2026wing}.
Their cost grows with the data scale, yet even tens of thousands of hours of pretraining
leave a large gap to the success rates achieved with grippers~\cite{lyu2026lda}.
Hand-centric methods design action representations or conditioning signals for the
hand~\cite{pang2026index,feng2026dqrise}.
These methods improve hand representations and arm--hand coordination, but do not target
errors in the predicted arm trajectory.
Post-training methods adapt the policy with human corrections or online reinforcement
learning~\cite{han2026dexhil,li2026handitl,xiao2026pld,ankile2025resfit}.
They use additional human interventions or online environment interactions during
post-training.
Instead, we analyze 211 failed rollouts of a strong flow-matching policy.
As shown in Fig.~\ref{fig:teaser}a, most of them (54\%) occur when the hand closes before
the arm reaches a suitable pose.
Such arm errors are small in magnitude and receive little weight under the uniform
regression loss of the action head, although they decide whether the grasp succeeds.
This raises a question: \textit{can arm errors be corrected without additional data or
pretraining?}

To answer this question, we build \method{} on StarVLA-GR00T-Qwen3~\cite{starvla2025}.
It keeps that model's backbone and flow head, and refines the predicted velocity in the
frequency domain.
We decompose this velocity with a wavelet transform, which localizes each frequency band
in time and lets a refinement target specific action steps.
It consists of a low-band adapter for the low-frequency band (low band) and a high-band
corrector for the high-frequency band (high band).
Both are initialized to zero, and training starts from the original action head.
The module acts only on the velocity that head already predicts, so the backbone and the
flow head stay unchanged and only a small number of parameters is added.

To restore the coarse arm trajectory, we first examine the low band, where the predicted
trajectory is slightly attenuated relative to the demonstrations (Fig.~\ref{fig:teaser}b).
Correcting the full velocity would restore this trajectory but also disturb the
fine-scale motion.
The low-band adapter avoids this by editing only the Haar approximation coefficients.
With only a few such coefficients per joint, it raises the coarse shape of the chunk and
leaves the fine-scale motion intact.
In our analysis, the adapter lowers the low-band error, while the high-band error stays
almost unchanged.

For the fine-scale motion, we turn to the high band, where the predicted arm motion is
almost uncorrelated with the demonstrations and acts as jitter (Fig.~\ref{fig:teaser}b).
This motion should be corrected rather than amplified, and each correction must land on
the right step, band and joint.
Prior frequency-domain policies use fixed DCT representations~\cite{zhong2025freqpolicy,su2025freqpolicy,pertsch2025fast}
or learnable wavelet lifting~\cite{huang2025wavelet} to represent and generate actions.
Our corrector instead refines the predicted velocity, which requires a detail coefficient
at every action step.
It obtains these coefficients with a learnable wavelet applied without decimation.
Within each band, temporal self-attention lets the correction at one step draw on the
whole chunk, and learnable gates weight the output for each band and each joint.
Without this context, a per-step MLP performs worse than the original action head.
With attention, the corrector removes about a quarter of the energy in the finest band
while keeping the component aligned with the demonstrations.
TFGCA~\cite{dong2026tfgca} refines hidden action tokens using wavelet features of an
action-space projection, whereas our corrector adds a residual directly to the predicted
velocity through its detail bands.

Overall, \method{} refines a flow-matching action head in two frequency bands without
additional data or pretraining.
The hands keep the commands of the original action head, and the refinement reaches the robot
only through the arm commands.
On the RoboCasa GR1 tabletop benchmark~\cite{nasiriany2024robocasa,bjorck2025gr00t}, it
achieves the highest average success rate among the compared methods
(Fig.~\ref{fig:teaser}c).
On six real-world tasks with two 7-DoF arms and two 20-DoF dexterous hands, it achieves
the highest success rate on every task.
Our main contributions are summarized as follows:
\begin{itemize}
  \item To correct arm errors in dexterous manipulation without additional data or
  pretraining, we propose \method{}, a lightweight wavelet module for flow-matching action
  heads.
  \item We design a low-band adapter that restores the coarse arm trajectory and a
  high-band corrector that removes misaligned fine-scale motion.
  \item Experiments on the RoboCasa GR1 tabletop benchmark and on a real dual-arm robot
  with dexterous hands show that \method{} achieves the highest average success rate.
  Ablations verify the role of each component.
\end{itemize}

\providecommand{\method}{DexWavelet}

\section{Related Work}
\label{sec:related}

\paragraph{Vision-language-action models.}
VLA policies map an image and a language instruction to robot controls.
RT-2~\cite{brohan2023rt2} and OpenVLA~\cite{kim2024openvla} fine-tune a vision-language
model to emit action tokens. Later work keeps the backbone and changes the action head,
with parallel regression in OpenVLA-OFT~\cite{kim2025oft} and compressed action tokens in
FAST~\cite{pertsch2025fast}. Humanoid systems such as GR00T~N1~\cite{bjorck2025gr00t} and
the continuous-head variants of StarVLA~\cite{starvla2025} attach a continuous head to a
large VLM and control arms, hands and a waist. Recent models further scale data, routing
or latent actions in the same
setup~\cite{lyu2026lda,zhang2026core,liu2026wing,kim2026rldx,qwenvla2026,ma2026dit4dit,wang2026vpvla}.
\method{} keeps such a stack and changes only how the velocity is formed from the action
tokens.

\paragraph{Diffusion and flow-matching action policies.}
Diffusion Policy~\cite{chi2023diffusion} denoises an action trajectory conditioned on
visual features. Flow matching~\cite{lipman2023flow} learns a velocity field along
conditional probability paths. $\pi_0$~\cite{black2024pi0} uses a flow-matching action
expert, and GR00T~N1~\cite{bjorck2025gr00t} a DiT~\cite{peebles2023dit} action head. Both
train their velocities with a regression loss that weights every component of the chunk
equally (Sec.~\ref{sec:prelim}). \method{} keeps the pretrained flow head, adds two
residual bands on top of its velocity and gives each band its own target.

\paragraph{Frequency-domain action modeling.}
FreqPolicy~\cite{zhong2025freqpolicy} maps action chunks to DCT coefficients and generates
them coarse to fine. Wavelet Policy~\cite{huang2025wavelet} learns a lifting scheme and
predicts trajectories scale by scale. Both rebuild the policy around a spectral generator.
\method{} instead assumes that the base flow head already predicts a usable coarse
velocity, and adds separately supervised residuals on its bands: a Haar low band on the
approximation coefficients and a stationary CDF~5/3 high
band~\cite{cohen1992biorthogonal,shensa1992discrete} with a bounded, token-level
correction.

\providecommand{\method}{DexWavelet}
\providecommand{\R}{\mathbb{R}}
\providecommand{\sg}{\operatorname{sg}}

\section{Method}
\label{sec:method}

\begin{figure*}[t]
  \centering
  \includegraphics[width=\textwidth]{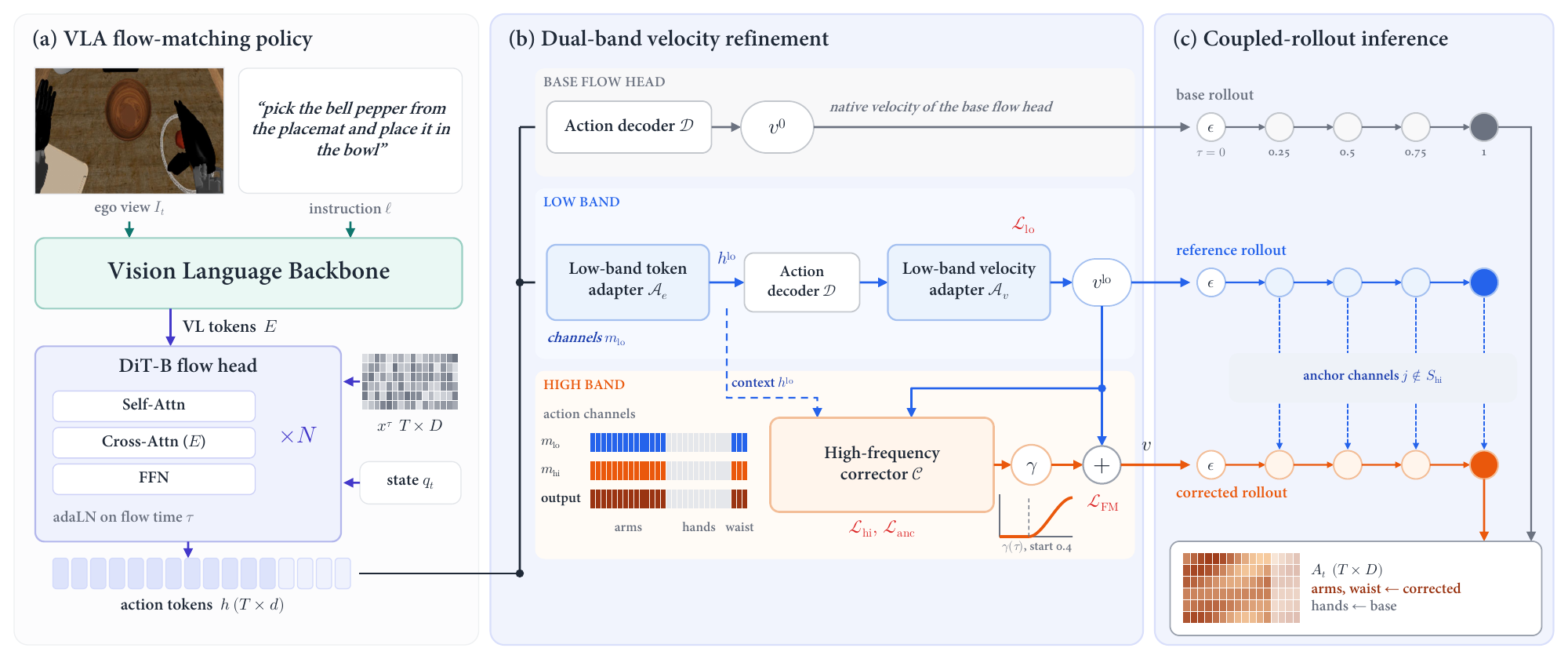}
  \caption{\textbf{Overview of \method{}.}
  \textbf{(a)}~The vision-language backbone encodes the observation into tokens $E$. The
  DiT flow head maps the noisy chunk $x^\tau$ to action tokens $h$.
  \textbf{(b)}~The base decoder gives $v^{0}$. The low band (blue) edits only the Haar
  approximation and gives $v^{\mathrm{lo}}$. The high band (orange) adds the gated output
  of the corrector $\mathcal{C}$. Both bands act on the arm and waist channels, and red
  terms mark the losses.
  \textbf{(c)}~Three rollouts share the noise and the backbone features. After every step,
  the corrected rollout is reset to the reference outside $S_{\mathrm{hi}}$. The executed
  chunk takes the arms from the corrected rollout and the hands and waist from the base
  rollout.}
  \label{fig:overview}
\end{figure*}

\method{} starts from StarVLA-GR00T-Qwen3~\cite{starvla2025} and refines the velocity of
its GR00T-style flow head in two frequency bands. The Qwen3-VL backbone and the flow head
are unchanged; each band is an added operator. Sec.~\ref{sec:prelim} introduces that base
policy.
Its regression loss is dominated by the smooth, large-amplitude part of the motion. The
fine-scale part of the chunk is therefore attenuated and poorly aligned with the
demonstrations. Sec.~\ref{sec:dualband} splits the velocity into a low-frequency band (low band) and a
high-frequency band (high band). The low band
edits the coarse trajectory through Haar approximation coefficients. The high band adds a
bounded residual on the arm and waist channels at late flow times.
Sec.~\ref{sec:corrector} specifies the high-band corrector. It keeps one wavelet detail
token per action step and refines each scale with temporal self-attention.
Sec.~\ref{sec:train_infer} gives each band its own training target. It also couples three
rollouts at inference, so the refinement reaches only the intended channels. Both bands
are residual and start at zero. \method{} thus begins from the StarVLA-GR00T-Qwen3 flow
head and only refines it.

\subsection{Preliminaries: Flow-Matching VLA Policy}
\label{sec:prelim}

A vision-language-action (VLA) policy observes an ego-view image $I_t$, a language
instruction $\ell$ and the proprioceptive state $q_t$. It predicts an action chunk
$A_t\in\R^{T\times D}$ of $T$ control steps and $D$ action channels. The policy executes
the first $H\le T$ steps and then replans. With two arms and two dexterous hands, the channels form arm, hand and
waist groups $S_{\mathrm{arm}}$, $S_{\mathrm{hand}}$ and $S_{\mathrm{waist}}$.

As shown in Fig.~\ref{fig:overview}(a), we build on a flow-matching policy. A pretrained
VLM encodes $(I_t,\ell)$ into vision-language tokens $E$. The action head is a
DiT~\cite{peebles2023dit} conditioned on the flow time $\tau$ through adaLN. It alternates
self-attention over state and action tokens with cross-attention to $E$. Given a noisy
chunk $x^\tau$, it outputs one token per action step,
$h=F_\theta(x^\tau,\tau,q_t,E)\in\R^{T\times d}$. An action decoder $\mathcal{D}$ maps
these tokens to the base velocity $v^0=\mathcal{D}(h)$. Following flow
matching~\cite{lipman2023flow} as used in GR00T~N1~\cite{bjorck2025gr00t}, a velocity $v$
is trained with
\begin{equation}
\begin{split}
  x^\tau &= (1-\tau)\,\epsilon+\tau A_t,\qquad \epsilon\sim\mathcal{N}(0,I),\\
  \mathcal{L}_{\mathrm{FM}} &= \mathbb{E}_{\tau,\epsilon}
  \big\lVert v(x^\tau,\tau)-v^\star\big\rVert_2^2 ,\qquad v^\star=A_t-\epsilon,
\end{split}
\label{eq:fm}
\end{equation}
where $\tau\sim p(\tau)$ is a shifted Beta distribution that favors noisy times. At test
time, $K$ Euler steps integrate $v$ from $x^0=\epsilon$ to the chunk.

Eq.~\eqref{eq:fm} weights every component of the velocity error equally. Yet the energy
of an action chunk concentrates at low temporal frequencies. The loss is therefore
dominated by the coarse trajectory, and the fine-scale structure receives little
gradient. The trained base head confirms this (Sec.~\ref{sec:exp_interp}). Its finest
detail band carries a small fraction of the demonstrated detail energy. It is also only
weakly correlated with the demonstrated detail. \method{} keeps the VLM and the DiT. It
changes only how the velocity is formed from $h$.

\subsection{Dual-Band Velocity Refinement}
\label{sec:dualband}

As shown in Fig.~\ref{fig:overview}(b), \method{} splits the base velocity $v^0$ into the low
band and the high band. The low band edits only the coarse shape of the chunk, given by the
Haar approximation coefficients. The high band adds a bounded residual on the wavelet
detail bands. The two bands need different operators. The low band changes a few smooth
coefficients per channel. The high band must place short-lived corrections at the right
action step, which requires full temporal resolution and context from the whole chunk.

Both bands act on $S_{\mathrm{hi}}=S_{\mathrm{arm}}\cup S_{\mathrm{waist}}$. Binary masks
$m_{\mathrm{lo}}=m_{\mathrm{hi}}\in\{0,1\}^{D}$ encode this set. Hand commands are
dominated by step-like open and close events. They remain with the base head.

The low band is built from an adapter $\mathcal{A}$ that sees only the coarse shape of its
input. Let $z$ be a sequence on the executed window and $c$ a context. $\mathcal{A}$ takes
a $J$-level Haar pyramid of $z$. It edits the approximation coefficients $a_J(z)$ with a
bottleneck MLP $\phi$ and keeps the detail coefficients:
\begin{equation}
  \mathcal{A}(z;c)=z+\Pi_{r}\Big(\mathcal{H}_J^{-1}\big[\,\phi\big(a_J(z);c\big),\,
  \mathbf{0}\,\big]\Big).
  \label{eq:lowadapter}
\end{equation}
Here $\mathcal{H}_J^{-1}$ inverts the pyramid with all detail coefficients set to zero.
$\Pi_r$ rescales the residual so that its RMS is at most $r$ times that of $z$. The
approximation keeps only $H/2^{J}$ coefficients per channel. $\mathcal{A}$ can thus change
the coarse shape of the chunk and nothing else (Prop.~\ref{prop:lowband}; Appendix~\ref{app:theory} proves all properties used in this
section). $\phi$ ends in a zero-initialized layer
with a learnable gate, so $\mathcal{A}$ starts as the identity. One adapter edits the
tokens, $h^{\mathrm{lo}}=\mathcal{A}_e(h)$. A second adapter refines the re-decoded
velocity with $h^{\mathrm{lo}}$ as context:
\begin{equation}
\begin{split}
  \tilde v &= v^0+m_{\mathrm{lo}}\odot\big(\mathcal{D}(h^{\mathrm{lo}})-v^0\big),\\
  v^{\mathrm{lo}} &= \tilde v+m_{\mathrm{lo}}\odot
  \big(\mathcal{A}_v(\tilde v;h^{\mathrm{lo}})-\tilde v\big).
\end{split}
\label{eq:lowband}
\end{equation}

The high band adds a fine-scale residual on top of the low band:
\begin{equation}
  v = v^{\mathrm{lo}} + \gamma(\tau)\; m_{\mathrm{hi}}\odot
      \delta_{\mathrm{hi}}\big(v^{\mathrm{lo}};h^{\mathrm{lo}}\big).
  \label{eq:highband}
\end{equation}
Here $\delta_{\mathrm{hi}}$ comes from the corrector $\mathcal{C}$ of
Sec.~\ref{sec:corrector}. It acts on the executed window and is zero beyond it. The time
gate is $\gamma(\tau)=s^2(3-2s)$ with $s=\mathrm{clip}\big((\tau-\tau_0)/(1-\tau_0),0,1\big)$.
It keeps the corrector off while $x^\tau$ is mostly noise. After the onset $\tau_0$, it
ramps the corrector in smoothly. The two bands thus divide the work along two axes. In
frequency, the low band writes approximation coefficients and the high band writes detail
bands. In flow time, the low band acts throughout integration and the high band acts near
its end.

\begin{figure}[t]
  \centering
  \includegraphics[width=\linewidth]{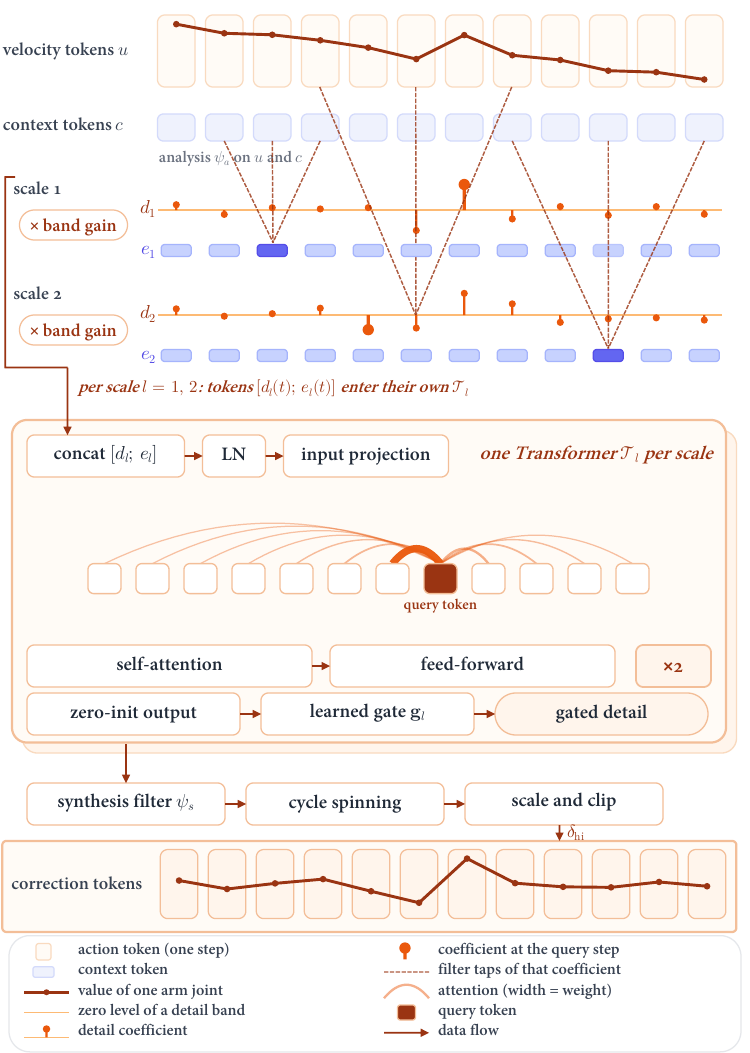}
  \caption{\textbf{Token-level high-band corrector $\mathcal{C}$.} Velocity and
  context tokens are split into undecimated detail bands with one token per action step.
  A separate Transformer per scale lets every detail token attend to the whole chunk.
  Synthesis, cycle spinning, scaling and clipping then give the correction tokens. One arm
  joint from a real rollout is plotted; the legend explains the marks.}
  \label{fig:token_detail}
\end{figure}

\subsection{Token-Level High-Band Corrector}
\label{sec:corrector}

The corrector $\mathcal{C}$ measures fine-scale content in learnable wavelet bands,
refines each scale with temporal attention, and bounds the result
(Fig.~\ref{fig:token_detail}).

\subsubsection{Learnable Stationary Biorthogonal Bands}
\label{sec:bands}
$\mathcal{C}$ takes the executed velocity tokens
$u=v^{\mathrm{lo}}_{1:H}\in\R^{H\times D}$. Its context tokens are
$c=W_c\,h^{\mathrm{lo}}_{1:H}\in\R^{H\times d_c}$, and its output is
$\delta_{\mathrm{hi}}\in\R^{H\times D}$. We start from the CDF~5/3 (LeGall) biorthogonal
pair~\cite{cohen1992biorthogonal}. It has an analysis high-pass filter $\psi_a^0$ and a
synthesis high-pass filter $\psi_s^0$. Both filters are learnable,
$\psi=\psi^0+\Delta\psi$, with $\Delta\psi=\mathbf{0}$ at initialization. Let
$\circledast_k$ denote temporal convolution with dilation $k$ and replicate padding. This
is the undecimated \`a~trous transform~\cite{shensa1992discrete}. The detail band at scale
$l\in\{1,\dots,L\}$ is
\begin{equation}
  d_l=(1+g_l)\,\big(\psi_a\circledast_{2^{l-1}}u\big),
  \label{eq:bands}
\end{equation}
with a learnable gain $g_l$ initialized to zero. The context band $e_l$ is computed in
the same way from $c$.
The bands are undecimated because a correction must land on a specific action step. A
decimated level-$l$ band keeps only $H/2^{l}$ coefficients and changes when the chunk
shifts by one step. The undecimated band keeps all $H$ entries and is shift-equivariant,
so its $t$-th entry is a local, scale-specific descriptor of action token $t$. The
symmetric CDF~5/3 pair has zero phase, so a detail response stays at the step where the
event happens (Props.~\ref{prop:shift} and~\ref{prop:cdf}). Learning $\Delta\psi$ adapts
the passband, while training starts from a valid wavelet pair.

\subsubsection{Per-Scale Temporal Attention and Synthesis}
\label{sec:attn}
Each scale has its own branch $\mathcal{T}_l$. It treats the $H$ entries of $[d_l;e_l]$ as
a token sequence. The branch applies LayerNorm and a projection to width $d_c$. It then
applies $N_b$ Pre-LN Transformer blocks with multi-head self-attention. A
zero-initialized output projection maps the result back to $D$ channels. The gate
$\mathbf{g}_l=2\sigma(\alpha_l)\,2\sigma(\beta_l)$ scales this output, with a scalar
$\alpha_l$ and a per-channel $\beta_l\in\R^{D}$. Every gate starts at one and can grow or
shrink per channel. The synthesis filter maps the residuals of all scales back to the
action domain:
\begin{equation}
  \hat\delta=\frac1L\sum_{l=1}^{L}\psi_s\circledast_{2^{l-1}}
  \Big(\mathbf{g}_l\odot\mathcal{T}_l\big([\,d_l;e_l\,]\big)\Big).
  \label{eq:synthesis}
\end{equation}
Attention is the core of the branch, because a high-band correction is non-local in
its causes. Whether token $t$ needs a sharper transition depends on where the contact
event falls and on the surrounding coarse motion. A pointwise MLP on $(d_l)_t$ cannot
represent this dependence, whereas each attention query sees all $H$ tokens of its scale.
Temporal position reaches the branch through the DiT tokens in $h^{\mathrm{lo}}$, which
carry learned position embeddings.

\subsubsection{Bounded Output}
\label{sec:bounds}
$\hat\delta$ is averaged over $S$ cycle spins, i.e., temporal shifts of the
replicate-padded sequence, which removes the remaining dependence on chunk alignment. The
output is $\delta_{\mathrm{hi}}=\eta\,\hat\delta$. Each channel $j$ is then rescaled so
that its RMS is at most $\kappa$ times that of $u_{:,j}$, with the rescaling factor
detached from the graph. Together with $\gamma(\tau)$, these bounds keep $\mathcal{C}$ a
small perturbation of the low-band flow (Prop.~\ref{prop:bound}). The output projections,
the last FFN layers, $\Delta\psi$ and $g_l$ all start at zero. Hence $\mathcal{C}\equiv0$
at initialization, and training starts exactly from the low-band policy
(Prop.~\ref{prop:init}).

\subsection{Training and Inference}
\label{sec:train_infer}

\subsubsection{Band-Aware Training Objective}
\label{sec:objective}
Besides flow matching, the objective has one term per band, an anchor that keeps the two
bands apart, and one term on the executed actions. The terms on actions use one-step clean
estimates. For a velocity $v'$, let $\hat A[v']=x^\tau+(1-\tau)\,v'$. We write
$\hat A=\hat A[v]$ and $\hat A^{\mathrm{lo}}=\hat A[v^{\mathrm{lo}}]$ for the full and
low-band estimates. $P_{\mathrm{lo}}$ maps a sequence to its $J$-level Haar approximation
coefficients. $P_{\mathrm{hi}}$ maps it to the $L$ detail bands of the corrector analysis,
averaged over the $S$ cycle spins. $\rho$ is a Charbonnier penalty on per-channel
normalized coefficients, and $\sg(\cdot)$ stops the gradient. All terms except
$\mathcal{L}_{\mathrm{FM}}$ use the executed window $1{:}H$. The band terms are
restricted to $S_{\mathrm{hi}}$.

\paragraph{Flow matching.}
The loss $\mathcal{L}_{\mathrm{FM}}$ of Eq.~\eqref{eq:fm} is applied to the full velocity
$v$ over the whole chunk. It keeps the refined policy a valid flow.

\paragraph{Low band.}
The low band is supervised by
\begin{equation}
  \mathcal{L}_{\mathrm{lo}}=\big\lVert r_v-\sg\big(v^\star-\tilde v\big)\big\rVert_2^2
  +w_a\,\frac{\lVert P_{\mathrm{lo}}(\hat A-A_t)\rVert_2^2}
  {\lVert P_{\mathrm{lo}}A_t\rVert_2^2},
  \label{eq:loss_lo}
\end{equation}
where $r_v=v^{\mathrm{lo}}-\tilde v$ is the velocity-adapter residual of
Eq.~\eqref{eq:lowband}. The first term asks the velocity adapter to recover what the
re-decoded tokens still miss. The second term, with relative weight $w_a$, supervises the
coarse shape of the chunk directly. It is normalized by the energy of the demonstrated
approximation.

\paragraph{High band.}
The high band is supervised only on the error it is meant to fix:
\begin{equation}
  \mathcal{L}_{\mathrm{hi}}=\rho\Big(P_{\mathrm{hi}}\big(\gamma(\tau)\,
  \delta_{\mathrm{hi}}\big)-\sg\big(P_{\mathrm{hi}}(v^\star-v^{0})\big)\Big).
  \label{eq:loss_hi}
\end{equation}
The target is the detail-band content of what the base head misses. The corrector
therefore learns a fine-scale residual and nothing else.

\paragraph{Band anchor.}
A separate anchor keeps the corrector from moving the coarse trajectory:
\begin{equation}
  \mathcal{L}_{\mathrm{anc}}=\big\lVert P_{\mathrm{lo}}\hat A
  -\sg\big(P_{\mathrm{lo}}\hat A^{\mathrm{lo}}\big)\big\rVert_2^2 .
  \label{eq:loss_anc}
\end{equation}
Without this term, the high band could lower its loss by taking over the coarse error.
With it, the coarse shape of the chunk belongs to the low band alone.

\paragraph{Executed actions.}
Only the first $H$ actions reach the robot. One term therefore supervises the executed
window directly, in velocity, in the clean chunk and at its last executed step:
\begin{equation}
  \mathcal{L}_{\mathrm{exe}}=\lVert(v-v^\star)_{1:H}\rVert_2^2
  +\tfrac12\lVert(\hat A-A_t)_{1:H}\rVert_2^2
  +\tfrac12\lVert\hat A_H-A_{t,H}\rVert_2^2 .
  \label{eq:exe}
\end{equation}

\paragraph{Full objective.}
The training loss is
\begin{equation}
  \mathcal{L}=\mathcal{L}_{\mathrm{FM}}
  +\lambda_{\mathrm{lo}}\mathcal{L}_{\mathrm{lo}}
  +\lambda_{\mathrm{hi}}\mathcal{L}_{\mathrm{hi}}
  +\lambda_{\mathrm{anc}}\mathcal{L}_{\mathrm{anc}}
  +\lambda_{\mathrm{exe}}\mathcal{L}_{\mathrm{exe}},
  \label{eq:total}
\end{equation}
where the $\lambda$ weight each term against $\mathcal{L}_{\mathrm{FM}}$. Training also
uses a few stabilizing terms with much smaller weights (Appendix~\ref{app:stab}).

\subsubsection{Coupled-Rollout Inference}
\label{sec:inference}
As shown in Fig.~\ref{fig:overview}(c), the VLM runs once per observation. Three rollouts
then start from the same noise $\epsilon$. The \emph{base} rollout follows $v^0$, the
\emph{reference} rollout $v^{\mathrm{lo}}$, and the \emph{corrected} rollout $v$. The DiT
couples all action dimensions. A residual restricted to $S_{\mathrm{hi}}$ would therefore
still let other channels drift across solver steps. After every Euler step, we reset the
corrected state to the reference outside $S_{\mathrm{hi}}$. The executed chunk takes the
arm channels from the corrected rollout. All other channels, hands and waist included,
come from the base rollout. The waist belongs to $S_{\mathrm{hi}}$ during training and
integration, because its motion is coupled with the arms. Its executed command, however,
is the base head's. The refinement thus reaches the robot only through the arms, where
fine-scale motion matters most. Sec.~\ref{sec:exp_scope} compares this choice with
executing the refinement on the hands or on all channels. The three rollouts share the
VLM features and differ only in $3K$ evaluations of the DiT.

\providecommand{\method}{DexWavelet}

\section{Experiments}
\label{sec:exp}

\subsection{Setup}
\label{sec:exp_setup}

\paragraph{Benchmark and protocol.}
We use the 24 GR1 Tabletop tasks of RoboCasa~\cite{nasiriany2024robocasa}. A Fourier
GR1 upper body with two 7-DoF arms, two 6-DoF hands and a 3-DoF waist performs them. Six
tasks are articulated: the robot places an object into a cabinet, drawer or microwave and
closes it. The other 18 move a novel object between two receptacles. A single policy is
trained on the 24{,}000 demonstrations (1{,}000 per task) of the GR00T simulation release.
We follow the StarVLA evaluation protocol~\cite{starvla2025}: 50 rollouts per task of at
most 720 control steps.

\paragraph{Baselines.}
We compare with the four official StarVLA action heads on a Qwen3-VL
backbone~\cite{starvla2025}, GR00T-N1.5~\cite{bjorck2025gr00t} and GR00T-N1.6, and with all
recent methods that report the 24 per-task success rates under this
protocol~\cite{ma2026dit4dit,wang2026vpvla,lyu2026lda,zhang2026core,liu2026wing,kim2026rldx}.
\method{} is StarVLA-GR00T-Qwen3 with the two wavelet bands added to its flow head. The
published StarVLA-GR00T-Qwen3 result is that same model without either band. Sources and
protocol differences are listed in Appendix~\ref{app:baselines}.

\paragraph{Implementation details.}
As in StarVLA-GR00T-Qwen3, the VLM is Qwen3-VL-4B~\cite{qwen3vl} and the flow head is a
16-layer DiT-B. It predicts
chunks of $T{=}16$ steps over $D{=}29$ channels, executes the first $H{=}12$ and integrates
$K{=}4$ Euler steps. The low band uses $J{=}2$ Haar levels and $r{=}0.03$. The corrector
uses $L{=}2$ scales with $N_b{=}2$ blocks of width $d_c{=}256$, $S{=}2$ cycle spins,
$\tau_0{=}0.4$ and $\eta{=}\kappa{=}0.0075$. All parameters, including the VLM, are trained
jointly with AdamW at a global batch of 256, and we report the checkpoint at 100k steps.
The two bands add 5.0M parameters, 3.0\% of the action head. Tab.~\ref{tab:hparams} in
Appendix~\ref{app:impl} lists all hyperparameters, loss weights and stabilizing terms.

\begin{table}[t]
\centering
\caption{\textbf{Success rates (\%) on RoboCasa GR1 Tabletop} (24 tasks, one multi-task policy, 50 rollouts per task), sorted by the reported average. Artic.: the six articulated pick-place-close tasks; Rearr.: the 18 novel-object rearrangement tasks. Per-task rates and sources are in Tab.~\ref{tab:main_full} of the appendix. \textbf{Bold}: best, \underline{underline}: second best. $^\dagger$51 rollouts per task. $^\ddagger$Mean of $5{\times}100$ rollouts per task.}
\label{tab:main}
\setlength{\tabcolsep}{4.0pt}
\renewcommand{\arraystretch}{0.95}
\footnotesize
\begin{tabular}{lccc}
\toprule
Method & Artic.\ (6) & Rearr.\ (18) & Avg.\ (24) \\
\midrule
StarVLA-FAST-Qwen3~\cite{starvla2025} & 35.0 & 40.3 & 39.0 \\
StarVLA-$\pi$-Qwen3~\cite{starvla2025} & 42.3 & 44.4 & 43.9 \\
GR00T-N1.6~\cite{starvla2025} & 24.2 & 55.4 & 47.6 \\
StarVLA-GR00T-Qwen3~\cite{starvla2025} & 50.3 & 47.0 & 47.8 \\
GR00T-N1.5~\cite{bjorck2025gr00t} & 45.3 & 49.1 & 48.0 \\
StarVLA-OFT-Qwen3~\cite{starvla2025} & 43.7 & 50.4 & 48.8 \\
DiT4DiT~\cite{ma2026dit4dit} & 50.3 & 50.9 & 50.8 \\
VP-VLA~\cite{wang2026vpvla} & 54.3 & 53.7 & 53.8 \\
LDA-1B$^\dagger$~\cite{lyu2026lda} & 56.3 & 55.1 & 55.4 \\
CoRE-VLA$^\ddagger$~\cite{zhang2026core} & 56.2 & 56.7 & 56.5 \\
WING~\cite{liu2026wing} & \textbf{59.7} & 57.0 & 57.7 \\
RLDX-1~\cite{kim2026rldx} & \underline{57.7} & \underline{59.0} & \underline{58.7} \\
\midrule
\rowcolor{oursbg}
\method{} (ours) & 56.0 & \textbf{60.4} & \textbf{59.3} \\
\bottomrule
\end{tabular}
\end{table}

\subsection{Main Results}
\label{sec:exp_main}

Tab.~\ref{tab:main} summarizes the comparison, and Tab.~\ref{tab:main_full} in
Appendix~\ref{app:more_sim} lists every task. \method{} reaches a 59.3\% average, the highest in the
comparison. It improves on StarVLA-GR00T-Qwen3, the model it is built on, by 11.5
points and on the strongest official StarVLA model, StarVLA-OFT-Qwen3, by 10.5 points. It
also outperforms LDA-1B (55.4), which pretrains on about 30k hours of human and robot
trajectories, and WING (57.7), which transfers latent actions from egocentric human video.
\method{} reaches this result from the benchmark demonstrations alone, on top of the VLM
initialization.
The gain is broad. \method{} matches or exceeds StarVLA-OFT-Qwen3 on 22 of the 24 tasks
and has the best rearrangement average (60.4 vs.\ 59.0 for RLDX-1). The largest margins
appear on placements that end in a tightly constrained pose: Plate$\to$Plate reaches 90\%
(next best 79.2\%) and Plate$\to$Pan 80\% (next best 68\%). There, small arm errors decide
success, which is the regime that the high band targets. Fig.~\ref{fig:qual} in
Appendix~\ref{app:qual} shows paired rollouts of the baseline and \method{} from identical initial scenes. On the articulated tasks,
\method{} (56.0) is on par with CoRE-VLA (56.2) and LDA-1B (56.3).

\paragraph{Where the gain comes from.}
Over StarVLA-GR00T-Qwen3, the gain concentrates on rearrangement (47.0$\to$60.4) rather
than on articulated tasks (50.3$\to$56.0). Two of the three tasks where \method{} falls
behind it are drawer tasks, which also require closing the drawer. The bands help most
where the final arm pose decides the task.

\begin{table}[t]
\centering
\caption{\textbf{Ablation of the high-band branch $\mathcal{T}_l$ against StarVLA-GR00T-Qwen3.} All rows follow the same evaluation protocol (24 tasks $\times$ 50 rollouts). The StarVLA-GR00T-Qwen3 row is the published result of that model without either band. All other rows train the same backbone and flow head on the benchmark demonstrations. The four variants and \method{} share the low band, the initialization and the 100k-step schedule, and differ only in $\mathcal{T}_l$. $L$ / depth: number of wavelet scales and Transformer blocks per scale. Artic.: the six articulated pick-place-close tasks; Rearr.: the 18 novel-object rearrangement tasks; $\Delta$: change in average success over StarVLA-GR00T-Qwen3.}
\label{tab:ablation}
\setlength{\tabcolsep}{1.5pt}
\footnotesize
\begin{tabular}{llccccc}
\toprule
Branch $\mathcal{T}_l$ & Mixing & $L$ / depth & Artic. & Rearr. & Avg. & $\Delta$ \\
\midrule
StarVLA-GR00T-Qwen3 & -- & -- & 50.3 & 47.0 & 47.8 & -- \\
\midrule
Per-step MLP & none & 2 / -- & 48.0 & 58.9 & 56.2 & +8.4 \\
Cross-attention & self+cross & 2 / 3 & 50.7 & 59.4 & 57.2 & +9.4 \\
Cross-attn., wide & self+cross & 3 / 4 & 53.7 & 57.9 & 56.8 & +9.0 \\
Self-attn., deep & self & 3 / 4 & 55.3 & 59.3 & 58.3 & +10.5 \\
\midrule
Self-attn. (\method{}) & self & 2 / 2 & \textbf{56.0} & \textbf{60.4} & \textbf{59.3} & \textbf{+11.5} \\
\bottomrule
\end{tabular}
\end{table}

\subsection{Which Part of the High Band Matters}
\label{sec:exp_ablation}

The ablation in Tab.~\ref{tab:ablation} replaces only the per-scale branch
$\mathcal{T}_l$ of Sec.~\ref{sec:attn}. The backbone, data, low band, initialization and
100k-step schedule stay fixed. For the variants, we report the best checkpoint on a
5k-step grid within 100k steps. \method{} is reported at its final checkpoint, so this
selection can only favor the variants. Per-task results are in
Tab.~\ref{tab:pertask_ablation} of the appendix.

\paragraph{Temporal attention within each scale is what helps.}
\method{} improves on StarVLA-GR00T-Qwen3 by 11.5 points
(Tab.~\ref{tab:ablation}): articulated tasks rise from 50.3 to 56.0, and rearrangement
from 47.0 to 60.4. Training this same backbone and flow head ourselves, without either
band, reaches 57.2, so the bands add 2.1 points on that run. Whether the bands help
depends on the operator in the high band. With a
per-step MLP on the same detail bands, success falls below the flow head alone (56.2),
with the largest drop on the articulated group (48.0). Separating the detail bands is
therefore not sufficient by itself. Per-scale self-attention gives 59.3\%, 3.1 points above
the MLP with identical bands. The correction for one action token depends on the rest of
the chunk, which a pointwise operator cannot see.

\paragraph{More capacity does not add.}
Cross-attention from the detail tokens to the DiT tokens reaches 57.2 and 56.8, and a
deeper three-scale self-attention branch reaches 58.3. The branch needs temporal context
within its own scale, not more parameters or more conditioning.

\begin{table}[t]
\centering
\caption{\textbf{Which channels execute the refinement.} One checkpoint, differing only at inference. \checkmark: this group of the executed chunk comes from the refined rollout, otherwise from the base rollout. $\Delta$: change in average success over Arm.}
\label{tab:scope}
\setlength{\tabcolsep}{3.0pt}
\footnotesize
\begin{tabular}{lccccccc}
\toprule
Variant & Arms & Hands & Waist & Artic. & Rearr. & Avg. & $\Delta$ \\
\midrule
Hand & -- & \checkmark & -- & \textbf{57.7} & 56.6 & 56.8 & $-2.5$ \\
All & \checkmark & \checkmark & \checkmark & 55.3 & 55.6 & 55.5 & $-3.8$ \\
\midrule
\rowcolor{oursbg}
Arm (\method{}) & \checkmark & -- & -- & 56.0 & \textbf{60.4} & \textbf{59.3} & -- \\
\bottomrule
\end{tabular}
\end{table}

\subsection{Which Channels Should Execute the Refinement}
\label{sec:exp_scope}

\method{} executes its refinement only on the arms (Sec.~\ref{sec:inference}).
Tab.~\ref{tab:scope} keeps the trained checkpoint and the three coupled rollouts and
changes only which channel groups of the executed chunk come from the corrected rollout.
\emph{Hand} takes the 12 hand channels from it, and \emph{All} takes all 29 channels.
Arm reaches the highest average (59.3\%). Hand loses 2.5 points and All 3.8 points, against
a standard error of about 1.4 points. Hand keeps the base arm commands, and its
rearrangement average falls from 60.4 to 56.6, most on tight placements such as
Plate$\to$Plate (90$\to$70\%). All lowers both groups, so the refined hand and waist
commands add errors that the arm refinement cannot offset. The learned gates agree: they
close on two of the three waist joints (Appendix~\ref{app:probe}; per-task results in
Appendix~\ref{app:more_sim}).
This agrees with Fig.~\ref{fig:teaser}a: the errors that decide success lie on the arm.

\begin{table}[t]
\centering
\caption{\textbf{Band-wise effect of the two bands} (arm channels, 24{,}572 probe states).
Changes (\%) relative to the base rollout $v^0$ of the per-band error, the $d_1$ energy and
its aligned part $\mathbb{E}[d_1d_1^{\star}]$, arm jerk and the executed-chunk error
(Exec.). $\rho$: correlation of $d_1$ with the demonstrated $d_1$.}
\label{tab:probe}
\setlength{\tabcolsep}{1.5pt}
\footnotesize
\begin{tabular}{lcccccccc}
\toprule
 & \multicolumn{3}{c}{Band error} & \multicolumn{3}{c}{$d_1$ band} & & \\
\cmidrule(lr){2-4}\cmidrule(lr){5-7}
Rollout & $a_2$ & $d_1$ & $d_2$ & Energy & Aligned & $\rho$ & Jerk & Exec. \\
\midrule
Base $v^0$ & -- & -- & -- & -- & -- & 0.085 & -- & -- \\
Low band $v^{\mathrm{lo}}$ & $-3.8$ & $-0.2$ & $-0.3$ & $-0.8$ & $+0.6$ & 0.086 & $-1.0$ & $-2.2$ \\
\rowcolor{oursbg}
Both bands $v$ & $\mathbf{-4.3}$ & $\mathbf{-4.1}$ & $\mathbf{-3.0}$ & $-26.1$ & $+0.8$ & \textbf{0.100} & $\mathbf{-28.6}$ & $\mathbf{-3.7}$ \\
\bottomrule
\end{tabular}
\end{table}

\begin{figure*}[t]
  \centering
  \includegraphics[width=0.9\textwidth]{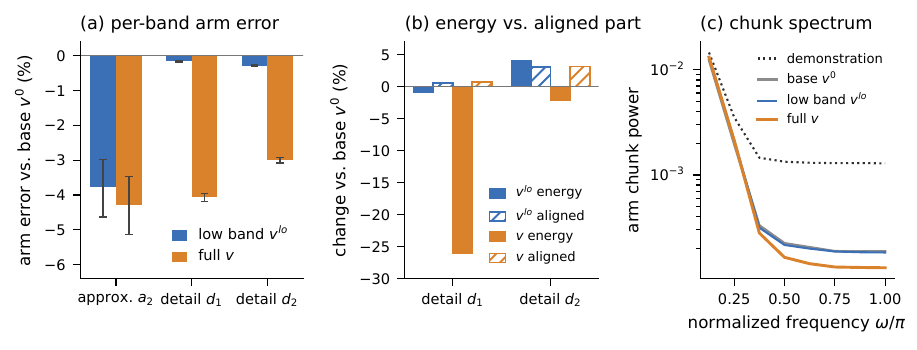}
  \vspace{-3.0mm}
  \caption{\textbf{What the high band changes in the predicted actions} (arm channels of the
  executed window, fixed CDF~5/3 bands $a_2,d_1,d_2$). \textbf{(a)}~Per-band squared error to
  the demonstration relative to $v^0$, with 95\% bootstrap intervals over episodes.
  \textbf{(b)}~Energy $\mathbb{E}[d^2]$ (solid) and aligned component
  $\mathbb{E}[d\,d^{\star}]$ (hatched) relative to $v^0$. \textbf{(c)}~Chunk spectra of the
  demonstrations and the three rollouts.}
  \label{fig:interp_effect}
\end{figure*}

\subsection{What the Wavelet Branch Does}
\label{sec:exp_interp}

\paragraph{Probe.}
On every second state of 8 demonstrations per task (24{,}572 states), we run the three
coupled rollouts of Sec.~\ref{sec:inference} from one shared noise sample: base ($v^0$),
reference ($v^{\mathrm{lo}}$) and corrected ($v$). Their arm chunks and the demonstrated
chunk are split by a fixed undecimated CDF~5/3 transform into an approximation band $a_2$
and detail bands $d_1$ (highest frequencies) and $d_2$. Appendix~\ref{app:probe} gives the
full statistics (Tab.~\ref{tab:probe_stats}) and the learned gates, spectra and filters
(Fig.~\ref{fig:interp_mechanism}).

\paragraph{Each band lowers its own error.}
The low band lowers the $a_2$ error by 3.8\% (95\% CI $[3.0,4.6]$) and leaves both detail
bands within 0.3\% of the base (Tab.~\ref{tab:probe}, Fig.~\ref{fig:interp_effect}a). The
high band then lowers the $d_1$ and $d_2$ errors by a further 3.9\% and 2.7\% and leaves
$a_2$ almost unchanged, so the full model reduces the error in every band. The spectra
agree (Fig.~\ref{fig:interp_effect}c): the low band raises the arm power by 6--9\% at
$\omega\le\pi/4$, and the high band lowers it above $\omega{=}\pi/2$ by 27--30\%.

\paragraph{The high band removes misaligned detail.}
The base head's $d_1$ band carries only 17\% of the demonstrated $d_1$ energy, and its
correlation with the demonstrated detail is 0.085. The high band removes 26\% of this
energy but keeps the aligned component (Fig.~\ref{fig:interp_effect}b). The correlation
thus rises to 0.100, arm jerk falls by 29\% and the executed arm error by 3.7\%
(Tab.~\ref{tab:probe}). The corrector does not chase the flat high-frequency floor of the
demonstrations (Fig.~\ref{fig:interp_effect}c), because its target in
Eq.~\eqref{eq:loss_hi} is the detail error of the base head. It acts as a learned
detail-band filter on the arms that cleans the fine-scale part the flow head gets wrong and
leaves the coarse trajectory to the low band.
The two bands thus fix the two arm errors of Fig.~\ref{fig:teaser}b.

\begin{table}[t]
    \centering
    \caption{\textbf{Real-robot success rates (\%)} on the six tasks of Fig.~\ref{fig:real_tasks} (appendix), with 20 trials per task. \textbf{Bold}: best, \underline{underline}: second best.}
    \label{tab:real}
    \footnotesize
    \setlength{\tabcolsep}{4.5pt}
    \begin{tabular}{lccccccc}
    \toprule
    Method & T1 & T2 & T3 & T4 & T5 & T6 & Avg. \\
    \midrule
    StarVLA-GR00T-Qwen3 & 60 & 35 & 45 & 25 & 25 & 20 & 35.0 \\
    GR00T-N1.6 & 60 & 35 & 45 & 35 & 30 & 40 & 40.8 \\
    GR00T-N1.7 & \underline{70} & \underline{50} & \underline{55} & \underline{50} & \underline{45} & \underline{45} & \underline{52.5} \\
    \midrule
    \rowcolor{oursbg}
    \method{} (ours) & \textbf{75} & \textbf{60} & \textbf{65} & \textbf{55} & \textbf{50} & \textbf{50} & \textbf{59.2} \\
    \bottomrule
    \end{tabular}
    \end{table}

\subsection{Real-Robot Experiments}
\label{sec:exp_real}

\paragraph{Setup.}
The robot has two 7-DoF Marvin Pro M6S arms and two Wuji Hand~2.2 (Beta) hands with 20
actuated DoF each, so the policy commands 54 joints. As in simulation, the refinement of
\method{} is executed on the arm channels. The six tasks test grasping and placement (T1),
pushing and stacking (T2), color grounding and thin-object insertion (T3), storing into an
articulated cabinet (T4), pouring (T5) and a bimanual handover (T6). Fig.~\ref{fig:real_tasks}
and Appendix~\ref{app:real} show and describe them. A trial succeeds only if all stages
are completed, and each method is evaluated in 20 trials per task. We compare with
StarVLA-GR00T-Qwen3~\cite{starvla2025}, GR00T-N1.6 and GR00T-N1.7~\cite{bjorck2025gr00t}.
GR00T-N1.7, the strongest baseline, is pretrained with about 20K hours of egocentric human
video (Appendix~\ref{app:real}).

\paragraph{Results.}
\method{} achieves the highest success rate on all six tasks (Tab.~\ref{tab:real}). Its
average of 59.2\% is 6.7 points above GR00T-N1.7, 18.4 points above GR00T-N1.6 and 24.2
points above StarVLA-GR00T-Qwen3, the same base model without the bands, and \method{}
adds no pretraining data of its own. The
largest gains over GR00T-N1.7 are on T2 and T3 (+10 points each). Both end in a precise
placement, where a small arm error at the end of the reach decides the task. This matches
the largest simulated margins on Plate$\to$Plate and Plate$\to$Pan. The gains on T1 and
T4--T6 are smaller (+5 points each). These tasks also depend on hand timing, wrist
rotation or bimanual coordination, which the arm-channel refinement does not target.

\section{Conclusion}
\label{sec:conclusion}

We presented \method{}, a lightweight module that refines the velocity of a flow-matching
action head in two wavelet bands to correct the arm errors behind most failures in
dexterous manipulation. A low-band adapter edits only the coarse Haar coefficients and
restores the attenuated arm trajectory. A high-band corrector applies per-scale temporal
self-attention to learnable undecimated wavelet bands and removes fine-scale motion that is
misaligned with the demonstrations. Without additional data or pretraining, \method{}
reaches the highest average success rate on the RoboCasa GR1 tabletop benchmark and on
real-world tasks with two dexterous hands, where it also surpasses a baseline pretrained
on large-scale human video. The refinement leaves hand timing and bimanual coordination to
the base head and requires additional DiT evaluations per chunk. Extending band-aware refinement to
the hands at a lower inference cost is a natural next step.

\section{LLM Usage Statement}
\label{app:llm_usage}

LLM-based tools were used solely to assist in refining
author-produced manuscript text, related work and citations,
code implementation, and experimental descriptions and analyses.
No LLM tools were used for figure generation, data creation
or annotation, or developing research ideas, hypotheses,
claims, or conclusions. The manuscript was not submitted
to an LLM for reviewer-style feedback. All AI-assisted
content was reviewed and verified by the authors, who
take full responsibility for the final work.

{
    \small
    \bibliographystyle{ieeenat_fullname}
    \bibliography{main}

@article{brohan2023rt2,
  title   = {{RT-2}: Vision-Language-Action Models Transfer Web Knowledge to Robotic Control},
  author  = {Brohan, Anthony and Brown, Noah and Carbajal, Justice and others},
  journal = {arXiv preprint arXiv:2307.15818},
  year    = {2023}
}

@article{kim2024openvla,
  title   = {{OpenVLA}: An Open-Source Vision-Language-Action Model},
  author  = {Kim, Moo Jin and Pertsch, Karl and Karamcheti, Siddharth and others},
  journal = {arXiv preprint arXiv:2406.09246},
  year    = {2024}
}

@inproceedings{chi2023diffusion,
  title     = {Diffusion Policy: Visuomotor Policy Learning via Action Diffusion},
  author    = {Chi, Cheng and Feng, Siyuan and Du, Yilun and Xu, Zhenjia and Cousineau, Eric and Burchfiel, Benjamin and Song, Shuran},
  booktitle = {Robotics: Science and Systems (RSS)},
  year      = {2023},
  doi       = {10.15607/RSS.2023.XIX.026},
  eprint        = {2303.04137v4},
  archivePrefix = {arXiv}
}

@inproceedings{zhong2025freqpolicy,
  title     = {{FreqPolicy}: Frequency Autoregressive Visuomotor Policy with Continuous Tokens},
  author    = {Zhong, Yiming and Liu, Yumeng and Xiao, Chuyang and Yang, Zemin and Wang, Youzhuo and Zhu, Yufei and Shi, Ye and Sun, Yujing and Zhu, Xinge and Ma, Yuexin},
  booktitle = {Advances in Neural Information Processing Systems (NeurIPS)},
  year      = {2025}
}

@inproceedings{huang2025wavelet,
  title     = {Wavelet Policy: Lifting Scheme for Policy Learning in Long-Horizon Tasks},
  author    = {Huang, Hao and Yuan, Shuaihang and Bethala, Geeta Chandra Raju and Wen, Congcong and Tzes, Anthony and Fang, Yi},
  booktitle = {Proceedings of the IEEE/CVF International Conference on Computer Vision (ICCV)},
  year      = {2025}
}

@inproceedings{peebles2023dit,
  title     = {Scalable Diffusion Models with Transformers},
  author    = {Peebles, William and Xie, Saining},
  booktitle = {Proceedings of the IEEE/CVF International Conference on Computer Vision (ICCV)},
  year      = {2023}
}

@article{bjorck2025gr00t,
  title   = {{GR00T N1}: An Open Foundation Model for Generalist Humanoid Robots},
  author  = {Bjorck, Johan and others},
  journal = {arXiv preprint arXiv:2503.14734},
  year    = {2025}
}

@inproceedings{lipman2023flow,
  title     = {Flow Matching for Generative Modeling},
  author    = {Lipman, Yaron and Chen, Ricky T. Q. and Ben-Hamu, Heli and Nickel, Maximilian and Le, Matt},
  booktitle = {International Conference on Learning Representations (ICLR)},
  year      = {2023}
}

@article{qwen3vl,
  title   = {{Qwen3-VL} Technical Report},
  author  = {{Qwen Team}},
  journal = {arXiv preprint arXiv:2511.21631},
  year    = {2025},
  url     = {https://arxiv.org/abs/2511.21631}
}

@article{cohen1992biorthogonal,
  title   = {Biorthogonal Bases of Compactly Supported Wavelets},
  author  = {Cohen, Albert and Daubechies, Ingrid and Feauveau, Jean-Christophe},
  journal = {Communications on Pure and Applied Mathematics},
  volume  = {45},
  number  = {5},
  pages   = {485--560},
  year    = {1992}
}

@article{shensa1992discrete,
  title   = {The Discrete Wavelet Transform: Wedding the {\`a} Trous and {Mallat} Algorithms},
  author  = {Shensa, Mark J.},
  journal = {IEEE Transactions on Signal Processing},
  volume  = {40},
  number  = {10},
  pages   = {2464--2482},
  year    = {1992}
}

@inproceedings{nasiriany2024robocasa,
  title     = {{RoboCasa}: Large-Scale Simulation of Everyday Tasks for Generalist Robots},
  author    = {Nasiriany, Soroush and Maddukuri, Abhiram and Zhang, Lance and Parikh, Adeet and Lo, Aaron and Joshi, Abhishek and Mandlekar, Ajay and Zhu, Yuke},
  booktitle = {Robotics: Science and Systems (RSS)},
  year      = {2024}
}

@misc{starvla2025,
  title        = {{StarVLA}: {RoboCasa} Evaluation},
  author       = {{StarVLA Contributors}},
  howpublished = {\url{https://starvla.github.io/docs/benchmarks/robocasa/}},
  year         = {n.d.},
  note         = {Accessed: 2026-11-10}
}

@inproceedings{black2024pi0,
  author    = {Black, Kevin and Brown, Noah and Driess, Danny and Esmail, Adnan and Equi, Michael Robert and Finn, Chelsea and Fusai, Niccolo and Groom, Lachy and Hausman, Karol and Ichter, Brian and Jakubczak, Szymon and Jones, Tim and Ke, Liyiming and Levine, Sergey and Li-Bell, Adrian and Mothukuri, Mohith and Nair, Suraj and Pertsch, Karl and Shi, Lucy Xiaoyang and Smith, Laura and Tanner, James and Vuong, Quan and Walling, Anna and Wang, Haohuan and Zhilinsky, Ury},
  title     = {{$\pi_0$}: A Vision-Language-Action Flow Model for General Robot Control},
  booktitle = {Proceedings of Robotics: Science and Systems (RSS)},
  year      = {2025},
  doi       = {10.15607/RSS.2025.XXI.010}
}

@inproceedings{kim2025oft,
  author    = {Kim, Moo Jin and Finn, Chelsea and Liang, Percy},
  title     = {Fine-Tuning Vision-Language-Action Models: Optimizing Speed and Success},
  booktitle = {Proceedings of Robotics: Science and Systems (RSS)},
  year      = {2025},
  doi       = {10.15607/RSS.2025.XXI.017}
}

@inproceedings{pertsch2025fast,
  title     = {{FAST}: Efficient Action Tokenization for Vision-Language-Action Models},
  author    = {Pertsch, Karl and Stachowicz, Kyle and Ichter, Brian and Driess, Danny and Nair, Suraj and Vuong, Quan and Mees, Oier and Finn, Chelsea and Levine, Sergey},
  booktitle = {Proceedings of Robotics: Science and Systems (RSS)},
  year      = {2025},
  doi       = {10.15607/RSS.2025.XXI.012}
}

@article{ma2026dit4dit,
  title   = {{DiT4DiT}: Jointly Modeling Video Dynamics and Actions for Generalizable Robot Control},
  author  = {Ma, Teli and Zheng, Jia and Wang, Zifan and Jiang, Chunli and Cui, Andy and Liang, Junwei and Yang, Shuo},
  journal = {arXiv preprint arXiv:2603.10448},
  year    = {2026}
}

@article{wang2026vpvla,
  title   = {{VP-VLA}: Visual Prompting as an Interface for Vision-Language-Action Models},
  author  = {Wang, Zixuan and Chen, Yuxin and Liu, Yuqi and Ye, Jinhui and Chen, Pengguang and Lu, Changsheng and Liu, Shu and Yu, Bei and Jia, Jiaya},
  journal = {arXiv preprint arXiv:2603.22003},
  year    = {2026}
}

@inproceedings{lyu2026lda,
  title     = {{LDA-1B}: Scaling Latent Dynamics Action Model via Universal Embodied Data Ingestion},
  author    = {Lyu, Jiangran and Liu, Kai and Zhang, Xuheng and others},
  booktitle = {Proceedings of Robotics: Science and Systems (RSS)},
  year      = {2026},
  doi       = {10.15607/RSS.2026.XXII.210},
  eprint        = {2602.12215},
  archivePrefix = {arXiv}
}

@article{zhang2026core,
  title   = {{CoRE-VLA}: Towards Scalable and Robust Vision-Language-Action Modeling via Conditional Routing of Experts},
  author  = {Zhang, Haozhe and Li, Sixian and Zhang, Yifei and Huai, Zezheng and Chen, Hao and Shen, Chunhua and Gong, Jingjing and Qiu, Xipeng},
  journal = {arXiv preprint arXiv:2607.03693},
  year    = {2026}
}

@article{liu2026wing,
  title   = {World Action Learning via Interaction-Centric Spectral Latent Guidance},
  author  = {Liu, Zhiming and Miao, Yikun and Chen, Ying and others},
  journal = {arXiv preprint arXiv:2610.03607},
  year    = {2026}
}

@article{kim2026rldx,
  title   = {{RLDX-1} Technical Report},
  author  = {Kim, Dongyoung and Jang, Huiwon and Koo, Myungkyu and others},
  journal = {arXiv preprint arXiv:2605.03269},
  year    = {2026}
}

@article{qwenvla2026,
  title   = {{Qwen-VLA}: Unifying Vision-Language-Action Modeling across Tasks, Environments, and Robot Embodiments},
  author  = {{Qwen Team}},
  journal = {arXiv preprint arXiv:2605.30280},
  year    = {2026}
}

@article{starvla2026,
  title   = {{StarVLA}: A Lego-like Codebase for Vision-Language-Action Model Developing},
  author  = {{StarVLA Community}},
  journal = {arXiv preprint arXiv:2604.05014},
  year    = {2026}
}

@article{luo2025beingh0,
  title   = {{Being-H0}: Vision-Language-Action Pretraining from Large-Scale Human Videos},
  author  = {Luo, Hao and Feng, Yicheng and Zhang, Wanpeng and Zheng, Sipeng and Wang, Ye and Yuan, Haoqi and Liu, Jiazheng and Xu, Chaoyi and Jin, Qin and Lu, Zongqing},
  journal = {arXiv preprint arXiv:2507.15597},
  year    = {2025}
}

@inproceedings{wen2025dexvla,
  title     = {{DexVLA}: Vision-Language Model with Plug-In Diffusion Expert for General Robot Control},
  author    = {Wen, Junjie and Zhu, Yichen and Li, Jinming and Tang, Zhibin and Shen, Chaomin and Feng, Feifei},
  booktitle = {Proceedings of The 9th Conference on Robot Learning (CoRL)},
  series    = {PMLR},
  volume    = {305},
  pages     = {3094--3114},
  year      = {2025}
}

@article{pang2026index,
  title   = {Bridging the Morphology Gap: Adapting {VLA} Models to Dexterous Manipulation via Intent-Conditioned Fine-Tuning},
  author  = {Pang, Chuanke and Huang, Junyi and Fang, Jianye and Zhao, Zhijun and Wang, Yaobing and Xu, Kun and Ding, Xilun},
  journal = {arXiv preprint arXiv:2606.12109},
  year    = {2026}
}

@article{han2026dexhil,
  title   = {{DexHiL}: A Human-in-the-Loop Framework for Vision-Language-Action Model Post-Training in Dexterous Manipulation},
  author  = {Han, Yifan and Chen, Zhongxi and Zhao, Yuxuan and Xu, Congsheng and Shao, Yanming and Peng, Yichuan and Mu, Yao and Lian, Wenzhao},
  journal = {arXiv preprint arXiv:2603.09121},
  year    = {2026}
}

@inproceedings{feng2026dqrise,
  title     = {Learning Dexterous Manipulation with Quantized Hand State},
  author    = {Feng, Ying and Fang, Hongjie and He, Yinong and Chen, Jingjing and Wang, Chenxi and He, Zihao and Liu, Ruonan and Lu, Cewu},
  booktitle = {2026 IEEE International Conference on Robotics and Automation (ICRA)},
  pages     = {13700--13707},
  year      = {2026},
  doi       = {10.1109/ICRA57385.2026.11696505},
  eprint        = {2509.17450},
  archivePrefix = {arXiv}
}

@article{li2026handitl,
  title   = {Hand-in-the-Loop: Improving {VLA} Policies for Dexterous Manipulation via Seamless Hand-Arm Intervention},
  author  = {Li, Zhuohang and Huang, Liqun and Xu, Wei and Zhu, Zhengming and Lin, Nie and Ma, Xiao and Sheng, Xinjun and Wen, Ruoshi},
  journal = {arXiv preprint arXiv:2605.15157},
  year    = {2026}
}

@inproceedings{su2025freqpolicy,
  title     = {{FreqPolicy}: Efficient Flow-based Visuomotor Policy via Frequency Consistency},
  author    = {Su, Yifei and Liu, Ning and Chen, Dong and Zhao, Zhen and Wu, Kun and Li, Meng and Xu, Zhiyuan and Che, Zhengping and Tang, Jian},
  booktitle = {Advances in Neural Information Processing Systems (NeurIPS)},
  year      = {2025}
}

@article{dong2026tfgca,
  title   = {Time-Frequency Geometric Cross-Attention for Chunked Vision-Language-Action Models},
  author  = {Dong, Shengye and Niu, Haochen and Liu, Hao and Lin, Peiwen and Wang, Chuang and Pang, Shanmin},
  journal = {arXiv preprint arXiv:2609.09925},
  year    = {2026}
}

@inproceedings{xiao2026pld,
  title     = {Self-Improving Vision-Language-Action Models with Data Generation via Residual {RL}},
  author    = {Xiao, Wenli and Lin, Haotian and Peng, Andy and Xue, Haoru and He, Tairan and Xie, Yuqi and Hu, Fengyuan and Wu, Jimmy and Luo, Zhengyi and Fan, Linxi and Shi, Guanya and Zhu, Yuke},
  booktitle = {International Conference on Learning Representations (ICLR)},
  year      = {2026}
}

@inproceedings{ankile2025resfit,
  title     = {Residual Off-Policy {RL} for Finetuning Behavior Cloning Policies},
  author    = {Ankile, Lars and Jiang, Zhenyu and Duan, Rocky and Shi, Guanya and Abbeel, Pieter and Nagabandi, Anusha},
  booktitle = {2026 IEEE International Conference on Robotics and Automation (ICRA)},
  pages     = {5789--5796},
  year      = {2026},
  doi       = {10.1109/ICRA57385.2026.11695959},
  eprint        = {2509.19301},
  archivePrefix = {arXiv}
}
}

\clearpage
\setcounter{page}{1}
\maketitlesupplementary
\appendix
\providecommand{\method}{DexWavelet}
\providecommand{\R}{\mathbb{R}}
\providecommand{\sg}{\operatorname{sg}}
\makeatletter
\@ifundefined{proposition}{\newtheorem{proposition}{Proposition}[section]}{}
\@ifundefined{proof}{\newenvironment{proof}{\par\noindent\textit{Proof.}\ }{\hfill$\square$\par\medskip}}{}
\@ifundefined{remark}{\newenvironment{remark}{\par\noindent\textit{Remark.}\ }{\par\medskip}}{}
\makeatother

This appendix first gives additional simulation results (Sec.~\ref{app:more_sim}), the
real-robot setup (Sec.~\ref{app:real}), qualitative rollouts from paired scenes
(Sec.~\ref{app:qual}), the failure analysis behind Fig.~\ref{fig:teaser}a
(Sec.~\ref{app:failure}) and the full probe statistics (Sec.~\ref{app:probe}). It then gives
the implementation details (Sec.~\ref{app:impl}) and formal properties of the dual-band
refinement with proofs (Sec.~\ref{app:theory}).

\section{Additional Simulation Results}
\label{app:more_sim}

\paragraph{Sources of the baselines.}
\label{app:baselines}
The official StarVLA results~\cite{starvla2025} pair a Qwen3-VL backbone with four action
heads: a GR00T-style DiT flow head, a $\pi_0$-style flow head~\cite{black2024pi0},
parallel regression (OFT~\cite{kim2025oft}) and FAST tokens~\cite{pertsch2025fast}.
GR00T-N1.6 is reported on the same page. GR00T-N1.5~\cite{bjorck2025gr00t} and CoRE-VLA
are taken from the per-task table of CoRE-VLA~\cite{zhang2026core}, and DiT4DiT, LDA-1B
and WING from that of WING~\cite{liu2026wing}. VP-VLA~\cite{wang2026vpvla} and
RLDX-1~\cite{kim2026rldx} are taken from their own per-task tables. LDA-1B uses 51 rollouts
per task, and CoRE-VLA averages five runs of 100 rollouts. Qwen-VLA-Instruct~\cite{qwenvla2026}
reports a 56.7\% average without a per-task breakdown and is therefore not listed.

\paragraph{How the reported numbers are rounded.}
Averages of our own rows are the mean of the listed per-task rates, to one decimal.
In Tab.~\ref{tab:main_full} and Tab.~\ref{tab:pertask_ablation}, \method{} averages
$59.33\%$ of its 24 tasks, reported as $59.3\%$.
For a transcribed baseline, the overall average is the number reported by the source
when that number differs from the mean of the rates we list.
GR00T-N1.5 is the clear case: the 24 rates in Tab.~\ref{tab:main_full} average to
$48.2\%$, and we keep the reported $48.0\%$. Its group averages, $45.3$ and $49.1$, are
the means of the listed tasks. CoRE-VLA's listed rates average to $56.55\%$, and we keep
the reported $56.5\%$.
GR00T-N1.6 per-task rates are copied from the StarVLA benchmark page. That page states
50 rollouts per task and still reports values that are not multiples of two, such as
$78.7\%$ on Plate$\to$Plate; we transcribe them and do not recompute them.
Shares in Tab.~\ref{tab:failure} are the count divided by 211 and rounded to the nearest
integer, so the 113 arm failures are $54\%$ ($113/211 = 53.6\%$).
The $d_1$ energy drop in Tab.~\ref{tab:probe} is $26.1\%$, computed before the entries of
Tab.~\ref{tab:probe_stats} are rounded. The ratio of those rounded energies is
$(5.35 - 3.96)/5.35 = 26.0\%$.

\paragraph{Per-task results.}
Tab.~\ref{tab:main_full} gives the per-task version of Tab.~\ref{tab:main}. \method{}
matches or exceeds StarVLA-OFT-Qwen3 on 22 of the 24 tasks and StarVLA-GR00T-Qwen3 on 21.
It is best on five tasks and among the best two on eight. Tab.~\ref{tab:pertask_ablation}
gives the per-task results of the ablation and of the channel-scope variants.

\paragraph{Channel scope in detail.}
Neither band edits the hand velocity, but the refined hand trajectory of the corrected
rollout still differs from the base one, because the DiT couples all channels across
solver steps. The refined arm states change the DiT input and thus the hand velocity at
later steps. Hand executes these refined hand commands and keeps the base arm commands, and its rearrangement average falls from 60.4 to 56.6.
The drop is concentrated on placements that end in a tight pose. Plate$\to$Plate, the
task with the largest margin in Tab.~\ref{tab:main_full}, falls from 90 to 70\%, and
Plate$\to$Cardboard box from 56 to 36\%. On the articulated tasks, Hand is 1.7 points above
Arm, within the standard error of about 2.9 points for 300 rollouts. All keeps the arm
refinement of \method{} and adds the refined hands and waist. It is nevertheless the
weakest variant and lowers both groups (55.3 and 55.6). This agrees with the learned
gates, which close on two of the three waist joints, and with the design choice of
Sec.~\ref{sec:dualband}: hand commands are dominated by step-like open and close events,
which a fine-scale refinement does not improve.

\begin{table}[t]
\centering
\caption{\textbf{Per-task success rates (\%) of the ablation (Tab.~\ref{tab:ablation}) and
channel-scope (Tab.~\ref{tab:scope}) variants.} MLP: per-step MLP; X: cross-attention;
X-w: wide cross-attention; S-d: deep self-attention; Ours: \method{}; Hand and All:
channel-scope variants of \method{}. 50 rollouts per task.}
\label{tab:pertask_ablation}
\setlength{\tabcolsep}{2.4pt}
\renewcommand{\arraystretch}{0.98}
\resizebox{\linewidth}{!}{%
\begin{tabular}{lccccc>{\columncolor{oursbg}}ccc}
\toprule
& \multicolumn{5}{c}{Branch $\mathcal{T}_l$} & & \multicolumn{2}{c}{Scope} \\
\cmidrule(lr){2-6}\cmidrule(lr){8-9}
Task & MLP & X & X-w & S-d & \multicolumn{1}{c}{Ours} & & Hand & All \\
\midrule
Bottle$\to$Cabinet & 60.0 & 46.0 & 68.0 & \textbf{74.0} & 72.0 &  & 78.0 & 72.0 \\
Can$\to$Drawer & 72.0 & 74.0 & 62.0 & \textbf{76.0} & 72.0 &  & 80.0 & 80.0 \\
Cup$\to$Drawer & \textbf{64.0} & 38.0 & 56.0 & 50.0 & 50.0 &  & 52.0 & 44.0 \\
Milk$\to$Microwave & 44.0 & \textbf{56.0} & 54.0 & \textbf{56.0} & 50.0 &  & 50.0 & 42.0 \\
Potato$\to$Microwave & 24.0 & 36.0 & 36.0 & 38.0 & \textbf{46.0} &  & 36.0 & 36.0 \\
Wine$\to$Cabinet & 24.0 & \textbf{54.0} & 46.0 & 38.0 & 46.0 &  & 50.0 & 58.0 \\
\midrule
CB$\to$Basket & 68.0 & 56.0 & 48.0 & 62.0 & \textbf{72.0} &  & 60.0 & 66.0 \\
CB$\to$Cardboard box & 56.0 & 54.0 & \textbf{62.0} & 54.0 & 56.0 &  & 50.0 & 56.0 \\
CB$\to$Pan & 70.0 & 74.0 & 68.0 & \textbf{76.0} & 72.0 &  & 72.0 & 66.0 \\
CB$\to$Pot & 70.0 & 56.0 & 62.0 & \textbf{74.0} & 66.0 &  & 76.0 & 70.0 \\
CB$\to$Tiered basket & 42.0 & 38.0 & 48.0 & \textbf{60.0} & 48.0 &  & 58.0 & 58.0 \\
PM$\to$Basket & 58.0 & \textbf{64.0} & 58.0 & 44.0 & 60.0 &  & 68.0 & 44.0 \\
PM$\to$Bowl & 52.0 & 66.0 & \textbf{68.0} & 62.0 & 64.0 &  & 48.0 & 66.0 \\
PM$\to$Plate & 76.0 & \textbf{78.0} & 74.0 & 64.0 & 66.0 &  & 64.0 & 70.0 \\
PM$\to$Tiered shelf & 28.0 & 22.0 & \textbf{32.0} & 28.0 & 28.0 &  & 30.0 & 20.0 \\
Plate$\to$Bowl & 54.0 & 56.0 & 50.0 & 62.0 & \textbf{70.0} &  & 62.0 & 60.0 \\
Plate$\to$Cardboard box & 58.0 & \textbf{70.0} & 50.0 & 64.0 & 56.0 &  & 36.0 & 32.0 \\
Plate$\to$Pan & 66.0 & \textbf{84.0} & 74.0 & 64.0 & 80.0 &  & 74.0 & 62.0 \\
Plate$\to$Plate & 72.0 & 76.0 & 72.0 & 76.0 & \textbf{90.0} &  & 70.0 & 82.0 \\
Tray$\to$Cardboard box & \textbf{66.0} & 62.0 & 60.0 & 64.0 & 50.0 &  & 62.0 & 50.0 \\
Tray$\to$Plate & 66.0 & 66.0 & 66.0 & \textbf{68.0} & 66.0 &  & 62.0 & 64.0 \\
Tray$\to$Pot & \textbf{70.0} & 60.0 & 64.0 & 54.0 & 64.0 &  & 56.0 & 60.0 \\
Tray$\to$Tiered basket & 50.0 & 48.0 & \textbf{58.0} & 50.0 & 48.0 &  & 50.0 & 38.0 \\
Tray$\to$Tiered shelf & 38.0 & 40.0 & 28.0 & \textbf{42.0} & 32.0 &  & 20.0 & 36.0 \\
\midrule
Artic.\ (6) & 48.0 & 50.7 & 53.7 & 55.3 & \textbf{56.0} &  & 57.7 & 55.3 \\
Rearr.\ (18) & 58.9 & 59.4 & 57.9 & 59.3 & \textbf{60.4} &  & 56.6 & 55.6 \\
\textbf{Avg.\ (24)} & 56.2 & 57.2 & 56.8 & 58.3 & \textbf{59.3} &  & 56.8 & 55.5 \\
\bottomrule
\end{tabular}}
\end{table}

\begin{table*}[t]
\centering
\caption{\textbf{Per-task success rates (\%) on RoboCasa GR1 Tabletop}, the full version of Tab.~\ref{tab:main} (24 tasks, one multi-task policy, 50 rollouts per task). Baselines are sorted by their reported average. Official StarVLA and GR00T-N1.6 rows are taken from the StarVLA benchmark page; other rows are transcribed from the per-task tables of the respective papers. CB: cutting board, PM: placemat. \textbf{Bold}: best, \underline{underline}: second best. $^\dagger$51 rollouts per task. $^\ddagger$Mean of $5{\times}100$ rollouts per task.}
\label{tab:main_full}
\setlength{\tabcolsep}{2.6pt}
\renewcommand{\arraystretch}{1.04}
\resizebox{\textwidth}{!}{%
\begin{tabular}{lcccccccccccc>{\columncolor{oursbg}}c}
\toprule
Task & \rotatebox{70}{StarVLA-FAST-Qwen3} & \rotatebox{70}{StarVLA-$\pi$-Qwen3} & \rotatebox{70}{GR00T-N1.6} & \rotatebox{70}{StarVLA-GR00T-Qwen3} & \rotatebox{70}{GR00T-N1.5} & \rotatebox{70}{StarVLA-OFT-Qwen3} & \rotatebox{70}{DiT4DiT} & \rotatebox{70}{VP-VLA} & \rotatebox{70}{LDA-1B$^\dagger$} & \rotatebox{70}{CoRE-VLA$^\ddagger$} & \rotatebox{70}{WING} & \rotatebox{70}{RLDX-1} & \rotatebox{70}{\method{} (ours)} \\
\midrule
\multicolumn{14}{l}{\textit{Pick, place and close (articulated)}} \\
Bottle$\to$Cabinet & 38.0 & 26.0 & 51.5 & 46.0 & 54.0 & 30.0 & 48.0 & 54.0 & \textbf{76.0} & 70.6 & 66.0 & 64.0 & \underline{72.0} \\
Can$\to$Drawer & 44.0 & 62.0 & 13.0 & \underline{80.0} & 50.0 & 76.0 & 74.0 & 72.0 & 71.0 & 73.0 & \textbf{90.0} & 74.0 & 72.0 \\
Cup$\to$Drawer & \underline{56.0} & 42.0 & 8.5 & 54.0 & 38.0 & 44.0 & 52.0 & 44.0 & 41.0 & 48.4 & 44.0 & \textbf{60.0} & 50.0 \\
Milk$\to$Microwave & 44.0 & 50.0 & 14.0 & 48.0 & \underline{60.0} & 44.0 & 50.0 & \textbf{74.0} & 52.0 & 56.2 & 58.0 & 48.0 & 50.0 \\
Potato$\to$Microwave & 14.0 & 42.0 & 41.5 & 28.0 & 32.0 & 32.0 & 36.0 & 34.0 & 41.0 & 38.0 & 38.0 & \underline{44.0} & \textbf{46.0} \\
Wine$\to$Cabinet & 14.0 & 32.0 & 16.5 & 46.0 & 38.0 & 36.0 & 42.0 & 48.0 & \underline{57.0} & 51.0 & \textbf{62.0} & 56.0 & 46.0 \\
\midrule
\multicolumn{14}{l}{\textit{Novel-object rearrangement}} \\
CB$\to$Basket & 54.0 & 40.0 & 58.0 & 48.0 & 38.0 & 50.0 & 52.0 & \underline{66.0} & 65.0 & 58.2 & 52.0 & \underline{66.0} & \textbf{72.0} \\
CB$\to$Cardboard box & 42.0 & 46.0 & 46.5 & 40.0 & 46.0 & 40.0 & 48.0 & 54.0 & \textbf{69.0} & 54.4 & 48.0 & \underline{64.0} & 56.0 \\
CB$\to$Pan & 58.0 & 60.0 & 68.5 & 68.0 & 58.0 & 70.0 & \textbf{76.0} & 74.0 & \underline{75.0} & 71.0 & 74.0 & 72.0 & 72.0 \\
CB$\to$Pot & 58.0 & 40.0 & 65.0 & 52.0 & 62.0 & 54.0 & 62.0 & 54.0 & 61.0 & 61.8 & \textbf{68.0} & 60.0 & \underline{66.0} \\
CB$\to$Tiered basket & 40.0 & 44.0 & 46.5 & \textbf{56.0} & 28.0 & 38.0 & 50.0 & \textbf{56.0} & 51.0 & \underline{53.6} & 44.0 & 46.0 & 48.0 \\
PM$\to$Basket & 36.0 & 44.0 & 58.5 & 42.0 & 30.0 & 32.0 & 50.0 & 48.0 & 53.0 & 54.4 & \textbf{68.0} & 56.0 & \underline{60.0} \\
PM$\to$Bowl & 38.0 & 52.0 & 57.5 & 44.0 & 60.0 & 58.0 & 56.0 & \textbf{74.0} & 55.0 & 59.4 & 60.0 & \underline{72.0} & 64.0 \\
PM$\to$Plate & 42.0 & 50.0 & 63.0 & 48.0 & 56.0 & 52.0 & 32.0 & \textbf{70.0} & 59.0 & \underline{66.4} & 52.0 & \textbf{70.0} & 66.0 \\
PM$\to$Tiered shelf & 18.0 & 28.0 & \underline{28.5} & 18.0 & \textbf{36.0} & 24.0 & 18.0 & 26.0 & 24.0 & 26.6 & \textbf{36.0} & 24.0 & 28.0 \\
Plate$\to$Bowl & 52.0 & 52.0 & 57.0 & 60.0 & 58.0 & 60.0 & 56.0 & 52.0 & 53.0 & 63.6 & \underline{68.0} & 56.0 & \textbf{70.0} \\
Plate$\to$Cardboard box & 30.0 & 40.0 & 43.5 & 50.0 & 44.0 & 50.0 & \underline{58.0} & 44.0 & 43.0 & 50.0 & 42.0 & \textbf{64.0} & 56.0 \\
Plate$\to$Pan & 48.0 & 36.0 & 51.0 & 54.0 & 60.0 & 66.0 & \underline{68.0} & 56.0 & 55.0 & 58.6 & 50.0 & 48.0 & \textbf{80.0} \\
Plate$\to$Plate & 50.0 & 48.0 & 78.7 & 70.0 & 64.0 & 68.0 & 58.0 & 62.0 & 61.0 & \underline{79.2} & 78.0 & 74.0 & \textbf{90.0} \\
Tray$\to$Cardboard box & 28.0 & 34.0 & 51.5 & 38.0 & 52.0 & 44.0 & 38.0 & 44.0 & \underline{65.0} & 55.4 & \textbf{70.0} & 62.0 & 50.0 \\
Tray$\to$Plate & 34.0 & 64.0 & \textbf{71.0} & 56.0 & 48.0 & 56.0 & 56.0 & 66.0 & 63.0 & \underline{70.4} & 62.0 & 64.0 & 66.0 \\
Tray$\to$Pot & 46.0 & 44.0 & \underline{64.5} & 50.0 & 60.0 & 62.0 & 54.0 & 38.0 & 55.0 & 58.6 & 64.0 & \textbf{74.0} & 64.0 \\
Tray$\to$Tiered basket & 36.0 & 50.0 & \underline{57.0} & 36.0 & 52.0 & 54.0 & 46.0 & \textbf{58.0} & 51.0 & 52.2 & 44.0 & 54.0 & 48.0 \\
Tray$\to$Tiered shelf & 16.0 & 28.0 & 31.5 & 16.0 & 32.0 & 30.0 & \underline{38.0} & 24.0 & 33.0 & 26.2 & \textbf{46.0} & 36.0 & 32.0 \\
\midrule
Avg.\ articulated (6) & 35.0 & 42.3 & 24.2 & 50.3 & 45.3 & 43.7 & 50.3 & 54.3 & 56.3 & 56.2 & \textbf{59.7} & \underline{57.7} & 56.0 \\
Avg.\ rearrangement (18) & 40.3 & 44.4 & 55.4 & 47.0 & 49.1 & 50.4 & 50.9 & 53.7 & 55.1 & 56.7 & 57.0 & \underline{59.0} & \textbf{60.4} \\
\midrule
\textbf{Average (24)} & 39.0 & 43.9 & 47.6 & 47.8 & 48.0 & 48.8 & 50.8 & 53.8 & 55.4 & 56.5 & 57.7 & \underline{58.7} & \textbf{59.3} \\
\bottomrule
\end{tabular}}
\end{table*}

\paragraph{Where the branch matters.}
The per-task ablation shows that the per-step MLP loses mainly on the articulated tasks.
Its articulated average is 48.0, against 56.0 for \method{}, while its rearrangement
average is only 1.5 points lower. The articulated tasks add a door or drawer closure after
the placement. Per-scale attention recovers this group and keeps the rearrangement
average.

\section{Real-Robot Details}
\label{app:real}

\begin{figure*}[t]
  \centering
  \includegraphics[width=\textwidth]{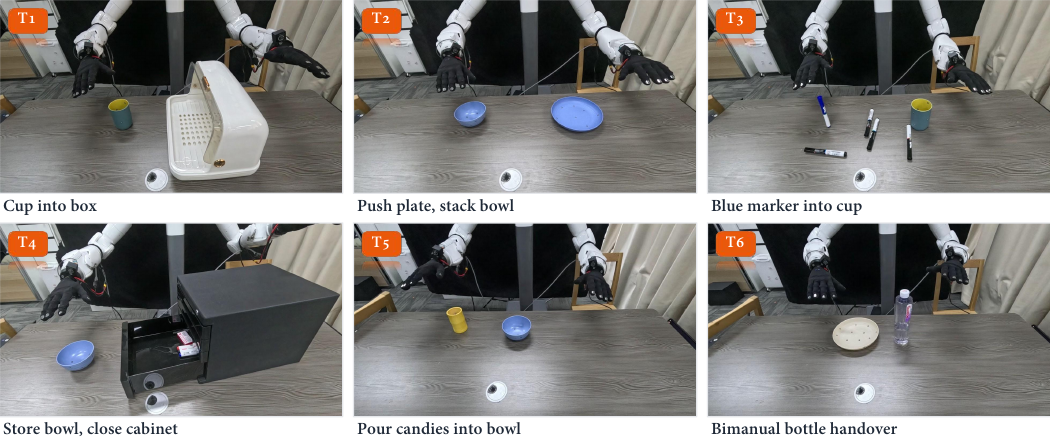}
  \caption{\textbf{Real-robot tasks.} Initial scenes of the six tasks on a dual-arm
  platform with two 7-DoF arms and two 20-DoF dexterous hands. Below each scene are the
  abilities that the task tests.}
  \label{fig:real_tasks}
\end{figure*}

\paragraph{Platform.}
The robot has two Marvin Pro M6S arms with 7 DoF each and two Wuji Hand~2.2 (Beta)
dexterous hands. Each hand has 20 actuated DoF, four per finger. The policy thus commands
$2{\times}7+2{\times}20=54$ joints. As in simulation, the refinement of \method{} is
executed on the arm channels, and the hand channels come from the base rollout
(Prop.~\ref{prop:bound}(iii)).

\paragraph{Tasks.}
Each of the six tasks (Fig.~\ref{fig:real_tasks}) tests a different combination of
abilities.
\textbf{T1}~(cup into box): put a cup into a storage box. It tests grasping, localization
and placement.
\textbf{T2}~(push plate, stack bowl): push a plate to the center of the table, then place a
bowl on it. It tests contact-rich pushing, multi-step execution and precise placement.
\textbf{T3}~(blue marker into cup): pick the blue marker among several markers and put it
into a cup. It tests color grounding, grasping a thin object and precise insertion.
\textbf{T4}~(store bowl, close cabinet): put a bowl into a storage cabinet and close it. It
tests multi-stage execution and interaction with an articulated object.
\textbf{T5}~(pour candies into bowl): pick up a cup of candies and pour them into a bowl. It
tests a stable grip, wrist rotation and control of pouring.
\textbf{T6}~(bimanual handover): pick up a water bottle with the left hand, hand it over to
the right hand and place it in a bowl. It tests bimanual coordination, handover and
placement.

\paragraph{Protocol and baselines.}
A trial counts as a success only if all stages of the task are completed. Each method is
evaluated in 20 trials per task, 120 in total. StarVLA-GR00T-Qwen3~\cite{starvla2025} pairs
a Qwen3-VL backbone with a GR00T-style DiT flow head, the same family as our simulation
reference, and uses neither band. GR00T-N1.6 and
GR00T-N1.7 are later releases of the GR00T family~\cite{bjorck2025gr00t}. GR00T-N1.7 uses
a Cosmos-Reason2-2B backbone and a 32-layer DiT head, and is pretrained with about 20K
hours of egocentric human video, as documented in its official
release.\footnote{\url{https://huggingface.co/blog/nvidia/gr00t-n1-7}}
\section{Qualitative Rollouts}
\label{app:qual}

\begin{figure*}[t]
  \centering
  \setlength{\tabcolsep}{1pt}
  \renewcommand{\arraystretch}{0.6}
  \begin{tabular}{@{}r@{\hspace{3pt}}cccccc@{}}
  & \small $t{=}45$ & \small $t{=}78$ & \small $t{=}96$ & \small $t{=}141$ & \small $t{=}180$ & \small $t{=}240$ \\
  \rotatebox{90}{\hspace{6pt}\small Baseline} &
  \includegraphics[width=0.158\textwidth]{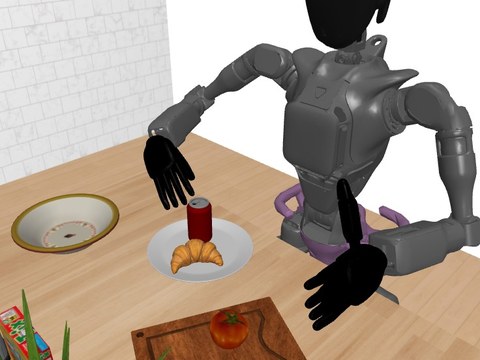} &
  \includegraphics[width=0.158\textwidth]{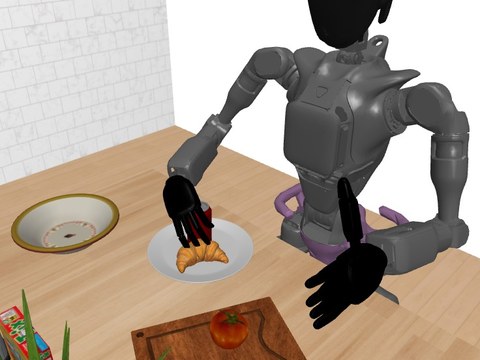} &
  \includegraphics[width=0.158\textwidth]{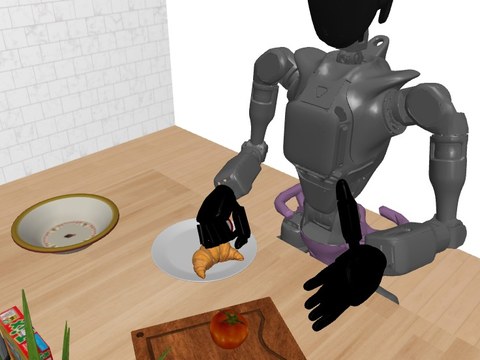} &
  \includegraphics[width=0.158\textwidth]{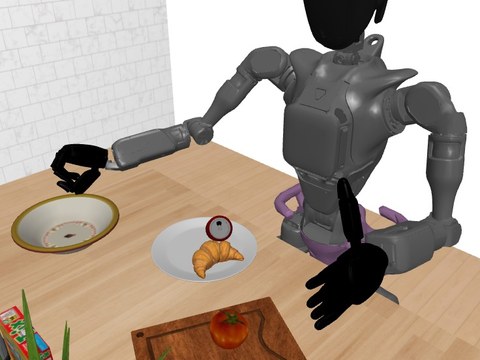} &
  \includegraphics[width=0.158\textwidth]{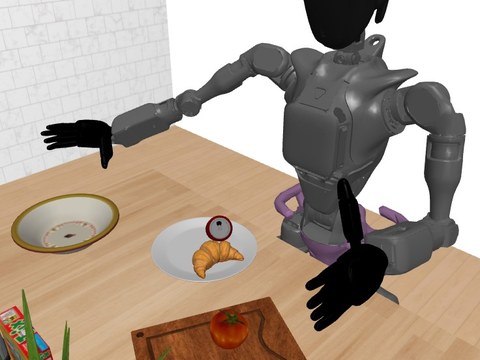} &
  \includegraphics[width=0.158\textwidth]{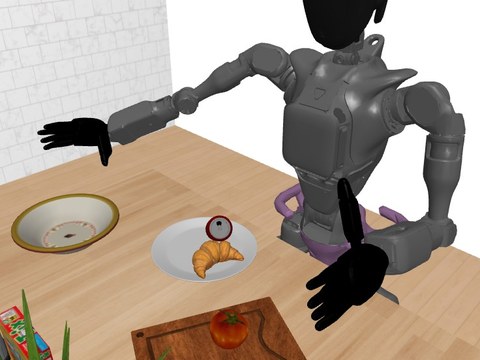} \\
  \rotatebox{90}{\hspace{6pt}\small \method{}} &
  \includegraphics[width=0.158\textwidth]{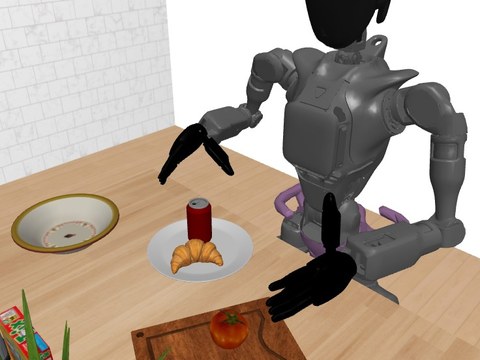} &
  \includegraphics[width=0.158\textwidth]{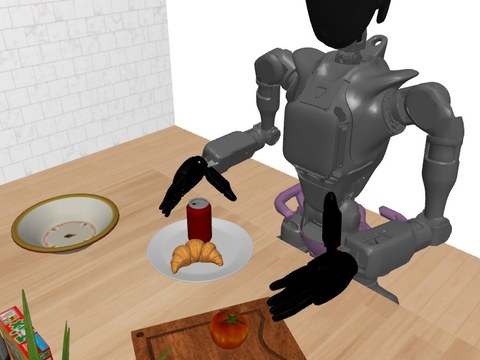} &
  \includegraphics[width=0.158\textwidth]{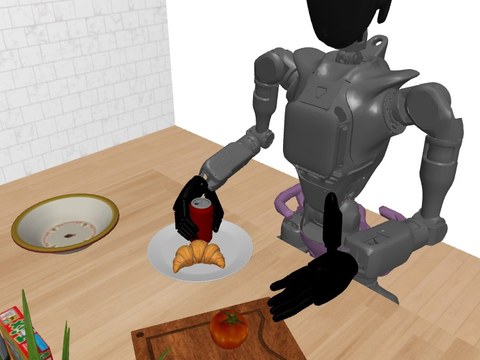} &
  \includegraphics[width=0.158\textwidth]{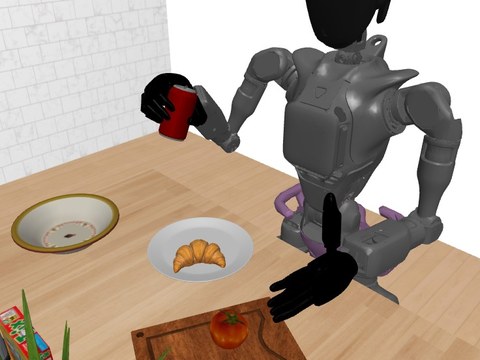} &
  \includegraphics[width=0.158\textwidth]{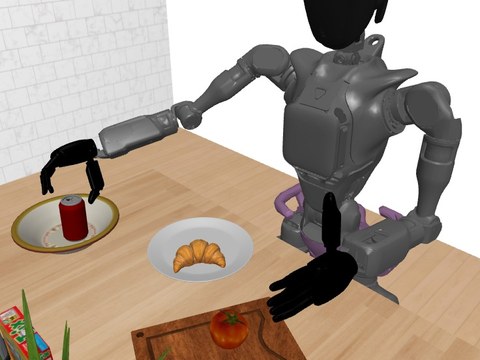} &
  \includegraphics[width=0.158\textwidth]{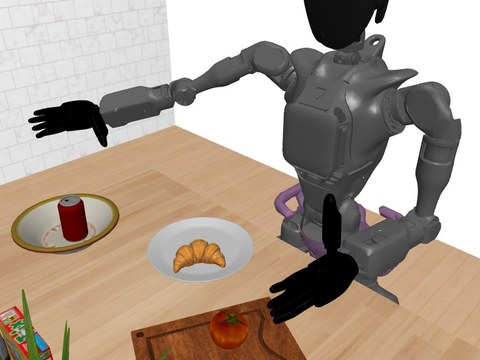} \\
  \end{tabular}
  \caption{\textbf{Rollouts from the same initial scene} (Plate$\to$Bowl, ``pick the can from
  the plate and place it in the bowl''), seen from a third-person camera that the policies
  do not observe; $t$ is the control step. Top: the flow-head baseline closes its hand
  before it encloses the can, knocks the can over and moves the empty hand to the bowl.
  Bottom: \method{}, started from the identical simulator state, grasps the can, carries it
  and places it in the bowl. The frames of Fig.~\ref{fig:teaser} are taken from these two
  rollouts.}
  \label{fig:qual}
\end{figure*}

\paragraph{Paired scenes.}
In our setup, resetting an environment with the same seed did not reproduce the object
placement exactly. To compare two policies from the same initial condition, we save
the complete simulator state at the start of a baseline rollout: the scene model, the
physics state and the episode metadata. We then restore it before a \method{} rollout and
regenerate the first observation from the restored state. We verified that the restored
state matches the saved one exactly. Both rollouts are filmed with free cameras that the
policies do not observe.

\paragraph{Example.}
Fig.~\ref{fig:qual} shows one pair from a scene in which the baseline failed with a
premature closure. The baseline's hand closes at about $t{=}78$, before it encloses the
can. The closing fingers knock the can over, and the arm carries the empty hand to the
bowl ($t{=}141$) and withdraws. From the same state, \method{} keeps the hand open until it
encloses the can ($t{=}96$), lifts it ($t{=}141$) and places it in the bowl ($t{=}180$). Such pairs
illustrate the failure mode of Sec.~\ref{app:failure}. They are selected examples, not a
statistical comparison. The success rates in Sec.~\ref{sec:exp} are the quantitative
evidence.

\section{Failure Analysis}
\label{app:failure}

\begin{table}[t]
\centering
\caption{\textbf{Causes of failure of the flow-head baseline} (our backbone and flow head
without either band), from 20 rollouts per task with privileged simulator state. The
group in brackets is the part of the body to which a cause is attributed. Share is the
count divided by 211, rounded to the nearest integer.}
\label{tab:failure}
\setlength{\tabcolsep}{4pt}
\resizebox{\linewidth}{!}{%
\begin{tabular}{lcccc}
\toprule
Cause [group] & Artic. & Rearr. & Total & Share \\
\midrule
Premature closure [arm] & 21 & 36 & 57 & 27.0\% \\
Placement error [arm] & 9 & 38 & 47 & 22.3\% \\
Door not closed [arm] & 7 & 0 & 7 & 3.3\% \\
No reach [arm] & 1 & 1 & 2 & 0.9\% \\
Grasp lost [hand] & 7 & 35 & 42 & 19.9\% \\
Grasp missed [hand] & 6 & 31 & 37 & 17.5\% \\
Other & 0 & 19 & 19 & 9.0\% \\
\midrule
Arm / hand / other & 38 / 13 / 0 & 75 / 66 / 19 & 113 / 79 / 19 & 54 / 37 / 9\% \\
Failures / rollouts & 51 / 120 & 160 / 360 & 211 / 480 & -- \\
\bottomrule
\end{tabular}}
\end{table}

\paragraph{Rollouts.}
Fig.~\ref{fig:teaser}a summarizes the failures of a strong flow-matching policy. We
analyze our backbone and flow head trained without either band, the 57.2\% model of
Sec.~\ref{sec:exp_ablation}. It is rolled out 20 times on each of the 24 tasks under the
evaluation protocol of Sec.~\ref{sec:exp_setup}. In these 480 rollouts it succeeds in 269
(56.0\%). Besides the policy inputs, we log the privileged simulator state at every step:
the joint positions, the positions of both end effectors and of the target object, and
the articulated fixture.

\paragraph{Events.}
In each episode, the active hand is the one whose end effector comes closest to the
object. Its flexion is the mean of its four finger joints. After the hand has first opened
(flexion below 0.5 for 10 steps, which skips the reset transient), a closure starts at the
first step from which the flexion stays above 0.5 for 10 steps. The object is held when
it is lifted by more than 3\,cm while the hand is closed. The grasp pose of an episode is
the hand position relative to the object at the closure. For every task, the successful
episodes define the suitable grasp poses. A closure pose is unsuitable when its distance
to the nearest successful pose exceeds the 90th percentile of the leave-one-out
nearest-neighbor distances among the successes. The arm is still approaching when the
hand gets more than 2\,cm closer to the object within 40 steps after the closure.

\paragraph{Causes.}
Every failed episode receives exactly one cause. A \emph{premature closure} [arm] closes
but never holds the object, while the arm is still approaching or the hand closes away
from every suitable grasp pose. \emph{No reach} [arm] never closes and never comes within
reach. A \emph{placement error} [arm] holds the object and then releases it outside the
target or never releases it. \emph{Door not closed} [arm] leaves the object in the target
but the door open. A \emph{missed grasp} [hand] closes at a suitable pose but never holds
the object, or never closes although the arm reached it. A \emph{lost grasp} [hand] holds
the object and then drops it while the hand is still closed. Remaining failures are
\emph{other}.

\paragraph{Result.}
Tab.~\ref{tab:failure} gives the breakdown. Arm errors cause 113 of the 211 failures,
reported as 54\% after rounding to the nearest integer, and hand errors 79 of 211,
reported as 37\%. Premature closure is the most frequent single cause (27\%), followed by
placement errors (22\%). On the articulated tasks, arm errors dominate even more
strongly (38 of 51). These are the errors that the arm refinement of \method{} targets.
Hand errors, in contrast, are left to the base head (Sec.~\ref{sec:exp_scope}).

\section{Probe Details}
\label{app:probe}

\begin{figure*}[t]
  \centering
  \includegraphics[width=\textwidth]{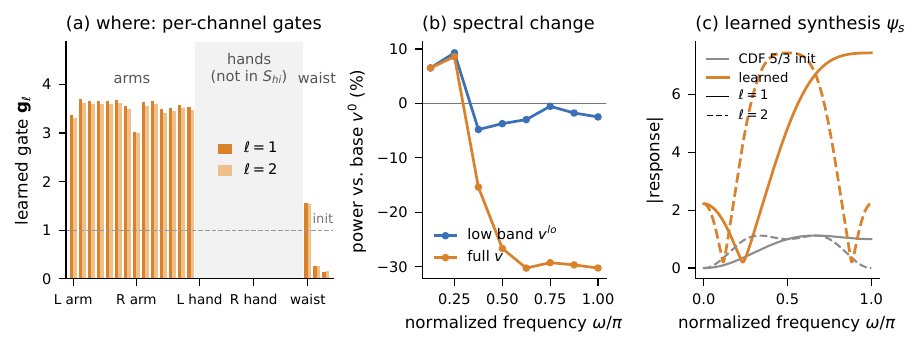}
  \caption{\textbf{What the high band learns.}
  \textbf{(a)}~Learned gates $\mathbf{g}_l=2\sigma(\alpha_l)\,2\sigma(\beta_l)$ per action
  channel (initialized at 1, dashed). Both scales open on all 14 arm joints and close on
  two of the three waist joints; the hands are outside $S_{\mathrm{hi}}$.
  \textbf{(b)}~Power spectrum of the predicted arm chunk relative to the base rollout
  $v^0$. The low band mainly raises frequencies up to $\omega{=}\pi/4$. Adding the high band
  leaves these frequencies unchanged and lowers the power above $\omega{=}\pi/2$ by 27--30\%.
  \textbf{(c)}~Frequency response of the synthesis filter $\psi_s$ at both dilations,
  learned (orange) vs.\ CDF~5/3 initialization (gray). Its gain at $\omega{=}\pi$ grows
  from 1.0 to 7.4.
  Statistics are computed on 24{,}572 states from 192 demonstrations (8 per task).}
  \label{fig:interp_mechanism}
\end{figure*}

\begin{table}[t]
\centering
\caption{\textbf{Band statistics of the probe} (arm channels, executed window, normalized
action units, 24{,}572 states). Energy $\mathbb{E}[b^2]$, error
$\mathbb{E}[(b-b^\star)^2]$ and aligned component $\mathbb{E}[b\,b^\star]$ of each band $b$,
where $b^\star$ is the band of the demonstrated chunk. Energy and aligned component of
$a_2$ are in units of $10^{-2}$, all other band entries in units of $10^{-5}$.}
\label{tab:probe_stats}
\setlength{\tabcolsep}{3.2pt}
\resizebox{\linewidth}{!}{%
\begin{tabular}{llcccc}
\toprule
& Band & Demo & Base $v^0$ & Ref.\ $v^{\mathrm{lo}}$ & Full $v$ \\
\midrule
Energy & $a_2$ & 15.06 & 14.88 & 15.23 & 15.22 \\
& $d_1$ & 31.62 & 5.35 & 5.31 & 3.96 \\
& $d_2$ & 7.60 & 2.65 & 2.76 & 2.59 \\
\midrule
Error & $a_2$ & -- & 22.22 & 21.38 & 21.27 \\
& $d_1$ & -- & 34.75 & 34.70 & 33.34 \\
& $d_2$ & -- & 6.16 & 6.14 & 5.97 \\
\midrule
Aligned & $a_2$ & -- & 14.96 & 15.13 & 15.13 \\
& $d_1$ & -- & 1.107 & 1.114 & 1.116 \\
& $d_2$ & -- & 2.044 & 2.107 & 2.107 \\
\midrule
\multicolumn{2}{l}{Arm jerk ($10^{-4}$)} & 46.75 & 7.57 & 7.49 & 5.41 \\
\multicolumn{2}{l}{Executed arm MSE ($10^{-5}$)} & -- & 42.53 & 41.60 & 40.96 \\
\bottomrule
\end{tabular}}
\end{table}

\paragraph{Protocol.}
The probe uses every second state of 8 demonstrations per task (192 episodes, 24{,}572
states). At each state, the three coupled rollouts are run from one shared noise sample.
All chunks are decomposed with the undecimated CDF~5/3 analysis at its initialization
$\psi_a^0$. This fixed basis is the same for all rollouts, so the
comparison does not depend on the learned filters. Confidence intervals are 95\%
bootstrap intervals over episodes.

\paragraph{Full statistics.}
Tab.~\ref{tab:probe_stats} lists the band statistics behind Fig.~\ref{fig:interp_effect}.
Three observations complement the main text. First, the detail bands carry little of the
demonstrated motion: $d_1$ and $d_2$ together hold 0.26\% of the summed band energy of
the demonstrations, and the approximation band holds the rest. Second, the detail error
is large relative to the detail energy. The base $d_1$ error is $1.10$ times the
demonstrated $d_1$ energy, while the $a_2$ error is $0.15\%$ of the $a_2$ energy. The
fine-scale part of the chunk is therefore where the base head is least accurate. Third,
the full model lowers the $d_1$ energy by 26.1\% (26.0\% from the rounded energies in
Tab.~\ref{tab:probe_stats}), while the aligned component rises by 0.8\%. The removed energy is thus not aligned with the demonstration, which is what
Fig.~\ref{fig:teaser}b depicts as jitter.

\paragraph{Where the branch acts.}
All gates start at 1 (Fig.~\ref{fig:interp_mechanism}a). After training, they average 3.55
and 3.49 on the arm joints at the two scales. Two of the three waist joints shrink to
0.26 and 0.15, and the remaining waist joint settles at 1.56. The band gains settle at
$1+g_l=0.53$ and $0.51$. Training thus routes the high band almost entirely to the arms.
These are exactly the channels that the coupled rollout writes to the executed chunk.

\paragraph{Which frequencies it changes.}
The low band raises the power of the arm chunk by 6--9\% at $\omega\le\pi/4$ and changes
higher frequencies by at most 5\% (Fig.~\ref{fig:interp_mechanism}b). At the three lowest
frequencies, the spectra of the full model and the reference differ by at most 0.7\%. At
$\omega\ge\pi/2$, the full model has 27--30\% less power than the base. This is the
division of labor that $\mathcal{L}_{\mathrm{anc}}$ asks for. It holds although the learned
synthesis filter passes low frequencies (Remark after Prop.~\ref{prop:cdf}). The learned
filters specialize: the analysis filter stays at its initialization, while the synthesis
filter learns how strongly to write back into the detail bands
(Fig.~\ref{fig:interp_mechanism}c).

\paragraph{Persistence of the correction.}
The magnitude of the correction varies by only 5.6\% (coefficient of variation) across
states. It is not elevated around the 254 grasp onsets of the probe either (ratio 1.00
within $\pm0.5$\,s of an onset, versus 1.00 at random times). The
correction is therefore persistent rather than event-triggered. It acts as a filter on the
detail bands of every chunk, not as a contact detector.

\section{Implementation Details}
\label{app:impl}

\begin{table}[t]
\centering
\caption{\textbf{Hyperparameters of \method{}} on RoboCasa GR1 Tabletop. Normalized action
units are used throughout.}
\label{tab:hparams}
\footnotesize
\setlength{\tabcolsep}{3pt}
\renewcommand{\arraystretch}{1.0}
\begin{tabular}{@{}p{0.50\linewidth}p{0.47\linewidth}@{}}
\toprule
Parameter & Value \\
\midrule
\multicolumn{2}{@{}l}{\textit{Backbone and flow head}} \\
VLM, image size & Qwen3-VL-4B, $224{\times}224$ \\
DiT-B layers / width / dropout & 16 / 1024 / 0.2 \\
Conditioning & adaLN on $\tau$, cross-attn.\ to $E$ \\
Chunk $T$ / executed $H$ / channels $D$ & 16 / 12 / 29 (14 arm, 12 hand, 3 waist) \\
Flow time & $\tau=1-b/s$, $b\sim\mathrm{Beta}(1.5,1)$, $s{=}0.999$ \\
Flow times per sample & 8 \\
Inference & $K{=}4$ Euler steps, $\tau_k{=}k/K$ \\
\midrule
\multicolumn{2}{@{}l}{\textit{Low band}} \\
Haar levels $J$ / window & 2 / executed window $1{:}H$ \\
Bottleneck width of $\mathcal{A}_e$, $\mathcal{A}_v$ & 256, 256 \\
Output scale of $\mathcal{A}_e$, $\mathcal{A}_v$ & 0.01, 0.08 \\
Residual RMS ratio $r$ & 0.03 \\
\midrule
\multicolumn{2}{@{}l}{\textit{High band}} \\
Scales $L$ (dilations) & 2 (1 and 2) \\
Initial filters $\psi_a^0$, $\psi_s^0$ & CDF~5/3 \\
$\mathcal{T}_l$: blocks / width / heads / FFN & 2 / 256 / 4 / $\times2$ \\
Time gate & smoothstep, $\tau_0{=}0.4$ \\
Cycle spins $S$ & 2, replicate padding \\
Output scale $\eta$ / RMS clip $\kappa$ & 0.0075 / 0.0075 per channel \\
Bands act on / executed on & arms and waist / arms \\
\midrule
\multicolumn{2}{@{}l}{\textit{Loss}} \\
$\lambda_{\mathrm{lo}}$ ($w_a$) / $\lambda_{\mathrm{hi}}$ & 0.05 (0.16) / 0.05 \\
$\lambda_{\mathrm{anc}}$ / $\lambda_{\mathrm{exe}}$ & 0.1 / 0.1 \\
Charbonnier $\epsilon_\rho$ & $10^{-3}$ \\
\midrule
\multicolumn{2}{@{}l}{\textit{Optimization}} \\
Optimizer & AdamW, $\beta{=}(0.9,0.95)$, $\epsilon{=}10^{-8}$ \\
Weight decay & $10^{-6}$ \\
Learning rate: VLM / head / other & $10^{-5}$ / $10^{-4}$ / $3{\times}10^{-5}$ \\
Schedule & 5k warm-up, cosine to $10^{-6}$ over 200k \\
Global batch & 256 (8 GPUs $\times$ 8 $\times$ 4 accum.) \\
Reported checkpoint / seed & 100k steps / 42 \\
\bottomrule
\end{tabular}
\end{table}

\paragraph{Architecture and training.}
Tab.~\ref{tab:hparams} lists all hyperparameters. The VLM, the DiT flow head, the decoders
and both bands are trained jointly. Each training example is paired with 8 independent
draws of the flow time and the noise, which share one VLM forward pass. The cosine
schedule decays over 200k steps, and we report the checkpoint at 100k steps. Shared
weights are initialized from a converged dual-band checkpoint with per-scale MLP branches.
The attention branches are new. Their zero-initialized outputs make the switch to
attention a no-op at the first step (Prop.~\ref{prop:init}).

\paragraph{Stabilizing terms.}
\label{app:stab}
Besides the five terms of Eq.~\eqref{eq:total}, training uses six terms with weights of at
most 0.01. Let $e_{\mathrm{hi}}(X)=\lVert P_{\mathrm{hi}}(X-A_t)\rVert_2^2$ be the
high-band error of a clean estimate $X$, $E_l(X)$ the mean energy of its scale-$l$ detail
band and $\Delta^{3}$ the third temporal difference. With $[x]_+=\max(x,0)$:
\begin{itemize}
\setlength\itemsep{1pt}
\item \emph{High-band guard} (weight 0.01):
$\big[e_{\mathrm{hi}}(\hat A)/e_{\mathrm{hi}}(\hat A^{0})-0.99\big]_+$, where $\hat A^{0}$
is the base estimate. Samples with $e_{\mathrm{hi}}(\hat A^{0})<10^{-5}$ are skipped.
\item \emph{Energy guard} (0.002):
$\sum_l\big[E_l(\hat A)/E_l(A_t)-1.05\big]_+^2$. It penalizes detail energy above that of
the demonstration.
\item \emph{Jerk guard} (0.005):
$\big[\lVert\Delta^{3}(\hat A-A_t)\rVert^2/\lVert\Delta^{3}(\hat A^{\mathrm{lo}}-A_t)\rVert^2-1.01\big]_+^2$.
\item \emph{First difference} (0.004): $\lVert\Delta(\hat A-A_t)\rVert_2^2$.
\item \emph{Adapter penalty} (0.0005): the mean squared residual of the two adapters.
\item \emph{Solver loss} (0.005): on $1/16$ of each batch, the exact $K$-step coupled
sampler of Sec.~\ref{sec:inference} is unrolled from noise, and its executed arm chunk
receives the high-band loss $\rho$ against the demonstration.
\end{itemize}
The three guards are one-sided. They are zero whenever the refined estimate is at least as
good as its reference, so they never pull a good estimate toward the reference.

\paragraph{Parameters and inference cost.}
The two bands add 4.98M parameters: 2.27M in the per-scale attention branches, 1.32M in
$\mathcal{A}_e$, 0.08M in $\mathcal{A}_v$, 1.31M in the two context projections and 18
filter and gain parameters. This is 3.0\% of the 164.3M parameters of the action head and
0.10\% of the 5.01B parameters of the full policy. At inference, the VLM runs once per
observation. The three coupled rollouts cost $3K{=}12$ DiT evaluations per chunk, compared
with $K{=}4$ for the base policy.

\section{Properties of the Dual-Band Refinement}
\label{app:theory}

This section states the properties that the method relies on and proves them. Throughout,
a sequence $z\in\R^{H\times D}$ lives on the executed window, and operations act on each
channel independently unless stated otherwise. $\lVert\cdot\rVert$ is the Frobenius norm,
and $\mathrm{rms}(z_{:,j})=\lVert z_{:,j}\rVert/\sqrt{H}$.

\paragraph{Zero initialization.}

\begin{proposition}[Exact start from the base policy]
\label{prop:init}
Let the last layers of $\phi$ in $\mathcal{A}_e$ and $\mathcal{A}_v$, the output
projections and last FFN layers of every $\mathcal{T}_l$, $\Delta\psi$ and $g_l$ be zero,
and let the gates be finite. Then $h^{\mathrm{lo}}=h$ and $v=v^{\mathrm{lo}}=v^{0}$ for
every input. The three coupled rollouts coincide, and the executed chunk equals the chunk
of the base rollout. If the gates are non-zero, the gradient of the training loss with
respect to the zero-initialized output layers is in general non-zero.
\end{proposition}

\begin{proof}
With a zero last layer, $\phi\equiv 0$. Hence $\mathcal{H}_J^{-1}[\mathbf 0,\mathbf 0]=0$,
and $\Pi_r(0)=0$, so $\mathcal{A}(z;c)=z$ and $h^{\mathrm{lo}}=\mathcal{A}_e(h)=h$. Then
$\mathcal{D}(h^{\mathrm{lo}})=v^0$ gives $\tilde v=v^0$, and $\mathcal{A}_v(\tilde v)=\tilde
v$ gives $v^{\mathrm{lo}}=v^0$ in Eq.~\eqref{eq:lowband}. In each $\mathcal{T}_l$, the
zero output projection makes the branch output zero, so $\hat\delta=0$ in
Eq.~\eqref{eq:synthesis}, $\delta_{\mathrm{hi}}=\eta\hat\delta=0$, and the per-channel
rescaling keeps it at zero. Eq.~\eqref{eq:highband} gives $v=v^{\mathrm{lo}}=v^0$. All three
rollouts start from the same $\epsilon$ and follow the same velocity, so they coincide at
every Euler step. The reset in Sec.~\ref{sec:inference} is then the identity, and the
executed chunk is the base chunk.
For the gradient, let $W$ be a zero-initialized output layer with input $a\neq 0$ and
output $y=Wa$, followed by a non-zero gate $g$. Then
$\partial\mathcal{L}/\partial W=g\,(\partial\mathcal{L}/\partial y)\,a^{\top}$, which is
non-zero whenever $\partial\mathcal{L}/\partial y\neq0$. All gates in \method{} are
initialized at $2\sigma(0)=1$.
\end{proof}

\begin{remark}
The same argument covers the switch from per-scale MLP branches to attention branches in
our training (Sec.~\ref{app:impl}). Any branch whose output layer starts at zero can be
added to a trained model without changing its function.
\end{remark}

\paragraph{The low band edits only approximation coefficients.}
Let $H$ be divisible by $2^{J}$ (here $H{=}12$, $J{=}2$). The orthonormal Haar pyramid
$\mathcal{H}_J$ maps $z$ to its approximation coefficients $a_J(z)\in\R^{H/2^J}$ and detail
coefficients $d_1(z),\dots,d_J(z)$. Let $V_J\subset\R^{H}$ be the span of the
indicators of the $H/2^J$ consecutive blocks of length $2^J$, and $W_j$ the span of the
level-$j$ Haar wavelets, so that $\R^H=V_J\oplus W_J\oplus\dots\oplus W_1$ is an orthogonal
decomposition.

\begin{proposition}[Band confinement of $\mathcal{A}$]
\label{prop:lowband}
For every input $z$ and context $c$, the residual $R=\mathcal{A}(z;c)-z$ of
Eq.~\eqref{eq:lowadapter} satisfies, in every channel,
\textup{(i)}~$R\in V_J$, i.e., $R$ is constant on each block of $2^{J}$ steps;
\textup{(ii)}~$d_j(\mathcal{A}(z;c))=d_j(z)$ for $j=1,\dots,J$; and
\textup{(iii)}~$\mathrm{rms}(R)\le r\,\mathrm{rms}(z)$.
\end{proposition}

\begin{proof}
(i)~$\mathcal{H}_J^{-1}$ is linear and orthogonal. With all detail coefficients set to
zero, it returns $\sum_b \phi_b\,2^{-J/2}\mathbb{1}_b$, where $\mathbb{1}_b$ is the
indicator of block $b$. This sequence lies in $V_J$. $\Pi_r$ multiplies its argument by a
scalar $\min\{1,\,r\,\mathrm{rms}(z)/\mathrm{rms}(\cdot)\}$, so $R$ stays in $V_J$.
(ii)~$d_j$ is linear, and $d_j(R)=0$ because $R\in V_J\perp W_j$. Hence
$d_j(z+R)=d_j(z)$.
(iii)~follows from the definition of $\Pi_r$.
\end{proof}

\begin{remark}
Prop.~\ref{prop:lowband} holds for each adapter on its own input. It is exact for
$\mathcal{A}_v$, whose input is the velocity. For $\mathcal{A}_e$, the confinement holds
on the action tokens. The decoder $\mathcal{D}$ is non-linear, so the velocity change it
induces need not lie in $V_J$. This is one reason for the second adapter
$\mathcal{A}_v$ and for the band anchor $\mathcal{L}_{\mathrm{anc}}$.
\end{remark}

\paragraph{Shift equivariance of the undecimated bands.}
Let $(S_s u)_t=u_{t-s}$ be a temporal shift, and let
$(\psi\circledast_k u)_t=\sum_i\psi_i\,u_{t-ki}$ be the dilated convolution of
Eq.~\eqref{eq:bands} on an infinite sequence. Let $\downarrow_2$ keep the even entries.

\begin{proposition}[Shift equivariance]
\label{prop:shift}
For every filter $\psi$, dilation $k$ and shift $s\in\mathbb{Z}$,
\begin{equation}
\psi\circledast_k S_s u=S_s(\psi\circledast_k u).
\label{eq:app_shift}
\end{equation}
For the decimated band
$\downarrow_2(\psi\circledast_1 u)$ and an odd shift $s$, no shift $s'$ satisfies
$\downarrow_2(\psi\circledast_1 S_s u)=S_{s'}\downarrow_2(\psi\circledast_1 u)$ for all
$u$, unless $\psi=0$. On a finite window with replicate padding, the equivariance of the
undecimated band holds exactly at every entry whose receptive field lies inside the
window both before and after the shift.
\end{proposition}

\begin{proof}
$(\psi\circledast_k S_s u)_t=\sum_i\psi_i u_{t-ki-s}=(\psi\circledast_k u)_{t-s}$. For the
decimated band, the coefficient of $u_n$ in $\downarrow_2(\psi\circledast_1 S_s u)_m$ is
$\psi_{2m-s-n}$, and in $S_{s'}\downarrow_2(\psi\circledast_1 u)_m$ it is
$\psi_{2m-2s'-n}$. Equality for all $u$ requires $\psi_{2m-s-n}=\psi_{2m-2s'-n}$ for all
$m,n$, i.e., $\psi_j=\psi_{j+s-2s'}$ for all $j$. For odd $s$, the period $s-2s'$ is odd
and thus non-zero. A finitely supported periodic sequence is zero. For the boundary
statement, replicate padding changes only entries whose receptive field leaves the
window.
\end{proof}

With $\psi_a$ of length three and dilation $k\le2$, the receptive field of an entry spans
at most five steps, so all interior entries of the $H{=}12$ window are exactly
equivariant. Cycle spinning averages the remaining boundary effects over the $S$
alignments. Each detail token can therefore be treated as a descriptor of one action step
in Sec.~\ref{sec:attn}.

\paragraph{Spectral properties of the CDF~5/3 initialization.}
For a symmetric filter, the frequency response
$\Psi(\omega)=\sum_i\psi_i e^{-\mathrm{i}\omega i}$, with indices centered at zero, is
real.

\begin{proposition}[Zero phase and vanishing moments]
\label{prop:cdf}
The initial filters $\psi_a^0=[-\frac12,1,-\frac12]$ and
$\psi_s^0=[\frac18,\frac14,-\frac34,\frac14,\frac18]$ have the real responses
\begin{equation}
\Psi_a^0(\omega)=2\sin^2\tfrac{\omega}{2},\qquad
\Psi_s^0(\omega)=-\sin^2\tfrac{\omega}{2}\,(2+\cos\omega).
\label{eq:app_cdf}
\end{equation}
Hence \textup{(i)}~both are zero-phase, so a detail response is centered at the step
that causes it; \textup{(ii)}~both have a double zero at $\omega=0$ and annihilate
constant and linear sequences; \textup{(iii)}~$|\Psi_s^0(\omega)|\le3\sin^2(\omega/2)$
with $|\Psi_s^0(\pi)|=|\Psi_a^0(\pi)|/2=1$; and \textup{(iv)}~at dilation $k$, the
analysis--synthesis chain of one scale has the response
\begin{equation}
\Psi_s^0(k\omega)\,\Psi_a^0(k\omega)=-2\sin^4\tfrac{k\omega}{2}\,(2+\cos k\omega),
\label{eq:app_chain}
\end{equation}
which vanishes to fourth order at $\omega=0$.
\end{proposition}

\begin{proof}
$\Psi_a^0(\omega)=1-\cos\omega=2\sin^2(\omega/2)$. For the synthesis filter,
$\Psi_s^0(\omega)=-\frac34+\frac12\cos\omega+\frac14\cos2\omega$. With
$\cos2\omega=2\cos^2\omega-1$, this is $\frac12\cos^2\omega+\frac12\cos\omega-1
=-\frac12(1-\cos\omega)(2+\cos\omega)=-\sin^2(\omega/2)(2+\cos\omega)$. Both responses
are real, which is (i). Both contain the factor $\sin^2(\omega/2)$, which has a double
zero at $\omega=0$. A double zero of the response is equivalent to $\sum_i\psi_i=0$ and
$\sum_i i\,\psi_i=0$, so constant and linear sequences are mapped to zero, which is (ii).
(iii)~follows from $2+\cos\omega\le3$, and $\Psi_s^0(\pi)=-1$, $\Psi_a^0(\pi)=2$.
Dilation by $k$ replaces $\omega$ by $k\omega$, and the product of the two responses in
Eq.~\eqref{eq:app_cdf} gives Eq.~\eqref{eq:app_chain}, which is (iv).
\end{proof}

\begin{remark}
Prop.~\ref{prop:cdf} describes the initialization. After training, the analysis filter
stays within 0.05 of $\psi_a^0$ in every tap, and its DC gain is 0.02. The synthesis
filter moves far from $\psi_s^0$: its gain is 7.4 at $\omega=\pi$ and 2.2 at $\omega=0$
(Fig.~\ref{fig:interp_mechanism}c). The trained corrector is therefore not high-pass by
construction. That it still leaves the coarse trajectory unchanged
(Sec.~\ref{app:probe}) is the effect of the band anchor $\mathcal{L}_{\mathrm{anc}}$ and
of the high-band target in Eq.~\eqref{eq:loss_hi}.
\end{remark}

\paragraph{Bounded deviation of the corrected rollout.}
Let $y_k$ and $x_k$ be the reference and corrected states after $k$ Euler steps,
$\tau_k=k/K$ and $\Delta=1/K$. Write $u_k=v^{\mathrm{lo}}(x_k,\tau_k)_{1:H}$ for the
executed low-band velocity of the corrected state, and $\gamma_k=\gamma(\tau_k)$.

\begin{proposition}[Bounded correction]
\label{prop:bound}
\textup{(i)}~For every state and flow time,
$\mathrm{rms}\big(\gamma(\tau)\,\delta_{\mathrm{hi},:,j}\big)\le\gamma(\tau)\,\kappa\,
\mathrm{rms}(u_{:,j})$ for each channel $j$, and the correction vanishes for
$\tau\le\tau_0$.
\textup{(ii)}~If $v^{\mathrm{lo}}(\cdot,\tau)$ is $\Lambda$-Lipschitz in the state, then
\begin{equation}
\lVert x_K-y_K\rVert\;\le\;\Delta\,\kappa\sum_{k=0}^{K-1}(1+\Delta\Lambda)^{K-1-k}\,
\gamma_k\,\lVert u_k\rVert .
\label{eq:app_bound}
\end{equation}
\textup{(iii)}~Outside $S_{\mathrm{hi}}$, $x_k$ equals $y_k$ for all $k$. The executed
chunk equals the corrected rollout on $S_{\mathrm{arm}}$ and the base rollout on all
other channels.
\end{proposition}

\begin{proof}
(i)~The per-channel rescaling of Sec.~\ref{sec:bounds} enforces
$\mathrm{rms}(\delta_{\mathrm{hi},:,j})\le\kappa\,\mathrm{rms}(u_{:,j})$. Multiplying by
$\gamma(\tau)\in[0,1]$ gives the bound. $\gamma(\tau)=0$ for $\tau\le\tau_0$ because then
$s=0$.
(ii)~Let $e_k=\lVert x_k-y_k\rVert$ and $e_0=0$. Before the reset, one Euler step of the
two rollouts gives
\begin{equation}
\begin{aligned}
\tilde x_{k+1}&=x_k+\Delta\big(v^{\mathrm{lo}}(x_k,\tau_k)+\gamma_k\, m_{\mathrm{hi}}\odot\delta_{\mathrm{hi}}\big),\\
y_{k+1}&=y_k+\Delta\, v^{\mathrm{lo}}(y_k,\tau_k).
\end{aligned}
\label{eq:app_euler}
\end{equation}
The reset replaces $\tilde x_{k+1}$ by $y_{k+1}$ outside $S_{\mathrm{hi}}$. It multiplies the difference
by the mask $m_{\mathrm{hi}}$ and cannot increase its norm. Using the Lipschitz bound and
(i), summed over channels,
\begin{equation}
e_{k+1}\le(1+\Delta\Lambda)\,e_k+\Delta\,\gamma_k\,\kappa\,\lVert u_k\rVert .
\label{eq:app_rec}
\end{equation}
Unrolling Eq.~\eqref{eq:app_rec} from $e_0=0$ gives Eq.~\eqref{eq:app_bound}.
(iii)~The reset sets the corrected state to the reference outside $S_{\mathrm{hi}}$ after
every step, and the executed chunk is assembled by construction.
\end{proof}

For our setting, $K{=}4$ and $\tau_0{=}0.4$, so only the last two Euler steps carry a
correction, with $\gamma(0.5)=0.074$ and $\gamma(0.75)=0.624$. With $\kappa=0.0075$,
Eq.~\eqref{eq:app_bound} becomes
\begin{equation}
\lVert x_4-y_4\rVert\le1.9{\times}10^{-3}\,\big[0.074\,(1+\Lambda/4)\lVert u_2\rVert+
0.624\,\lVert u_3\rVert\big].
\label{eq:app_bound_num}
\end{equation}
The probe of Sec.~\ref{app:probe} confirms this structure.
The measured RMS of the correction is zero at the first two Euler steps and
$6.9{\times}10^{-4}$ and $5.7{\times}10^{-3}$ at the last two. Their ratio of 8.3 is close
to $\gamma(0.75)/\gamma(0.5)=8.4$, so the size of the correction across solver steps is
set by the time gate.
Part~(iii) is what makes the channel-scope comparison of Sec.~\ref{sec:exp_scope} clean.
The variants differ only in the assembly of the executed chunk, and the hand commands of
\method{} are exactly those of the base rollout.

\end{document}